\documentclass[12pt]{article}

\usepackage{newtxtext,newtxmath}

\usepackage{graphicx}

\usepackage[letterpaper,margin=1in]{geometry}

\renewenvironment{abstract}
	{\quotation}
	{\endquotation}

\date{}

\makeatletter
\renewcommand{\fnum@figure}{\textbf{Figure \thefigure}}
\renewcommand{\fnum@table}{\textbf{Table \thetable}}
\makeatother

\usepackage{scicite}

\usepackage{url}

\usepackage[linesnumbered]{algorithm2e}
\SetKwRepeat{Do}{do}{while}

\def\scititle{
	Robust Proprioceptive Multi-Contact Detection and Estimation via Physically Plausible Distal-to-Proximal Recursion
}
\title{\bfseries \boldmath \scititle}

\author{
	Jonathan~Vorndamme$^{1}$,
	Mario~Tröbinger$^{1}$,
	and Sami~Haddadin$^{2\ast}$\and
	\small$^{1}$Technische Universität München (TUM), TUM School of Computation, Information and Technology (CIT),\and\small{Department of Computer Engineering, Munich Institute of Robotics and Machine Intelligence (MIRMI),}\and\small{Munich 80992, Germany.}\and
	\small$^{2}$Mohamed Bin Zayed University of Artificial Intelligence, Abu Dhabi, United Arab Emirates.\and
	\small$^\ast$Corresponding author. Email: Sami.Haddadin@mbzuai.ac.ae
}

\begin{document} 

\maketitle

\begin{abstract} \bfseries \boldmath
Reliable estimation of contact locations and wrenches is fundamental for any autonomous robot to perform robust task execution, maintain balance, and safely respond to unexpected collisions -- in particular in unstructured environments. 
Humanoid and other complex robots rely on monitoring and controlling multiple simultaneous contacts for locomotion and manipulation, making accurate multi-contact estimation critical for safe and adaptive behavior.

However, current approaches to proprioceptive multi-contact estimation are limited by insufficient real-time performance, fragility in noisy or dynamic settings, dependence on specialized, not yet technically mature sensing hardware, the inability to solve all theoretically solvable contact situations, and lack of actual certifiability, i.e., eligibility to be operated in reality under international legal and standardization frameworks. 
These limitations hinder their deployment in real-world, safety-critical applications.
This is particularly true for learning-based methods, which are inherently difficult to certify due to the absence of formal performance guarantees and the lack of reliable real-time hardware implementations.

In this work, we introduce a real-time, algebraic method for detecting and estimating multiple contact locations and wrenches for the most general contemporary mobile, tree-structured robot class. 
Our approach relies solely on proprioceptive sensing and extends single-contact estimation techniques by adopting a principle similar to predictive coding in neuroscience, where the constant expectation of contacts is validated for physical plausibility instead of relying on sensation alone. 
It integrates an arbitrary number of force/torque (F/T) sensors embedded along the kinematic chain, improving accuracy and the number of contacts that can be estimated simultaneously for the foreseeable tactile robot generations to come.
This endows robots equipped with the necessary sensing capabilities with the ability to perform \emph{whole-body collision estimation during manipulation}, as well as to support \emph{whole-body manipulation teaching}.

Existing robot datasets typically include only motion data, but lack high-quality, reproducible ground-truth contact information.
Therefore, for rigorous evaluation and benchmarking, we introduce a unique reproducible and easily extendable experimental dataset with ground-truth contact measurements, specifically designed for evaluating proprioceptive multi-contact estimation. 
We use this dataset to benchmark our algorithm against state-of-the-art methods, demonstrating a significant improvement in contact estimation performance, especially for complex multi-contact situations.
In the validation experiments, our method successfully resolved 97.9~\% of two-contact cases (compared to 93.0~\% achieved by the state of the art) and 94.7~\% of three-contact cases (compared to only 60.1~\%).

Our method builds on well-established, state-of-the-art mathematical foundations, ensuring bounded runtime, and relies solely on already today commercially available, safety-certified or at least safety-certifiable hardware.
If correctly coupled with state-of-the-art fail-safe safety locking system and functional safety functions of nowadays available robots, this combination makes the algorithm fully certifiable under current safety standards.
This breakthrough in multi-contact detection and Estimation has been achieved for the first time and paves the way for entirely new markets involving safe, everyday robotic systems at home, work, or in the hospital.
Beyond mere current impact, our solution is directly compatible with both current and the next foreseeable generations of collaborative, soft, and tactile robots, ensuring its continued relevance for decades to come.
\end{abstract}

\noindent
\subsection*{Introduction}
If recent trends continue, millions of robots -- ranging from mobile platforms and articulated arms to full humanoid systems -- are expected to enter our everyday home and work environments \cite{MoellerFurBatHae2021}. 
However, despite undoubtedly tremendous advances in robotic autonomy and learning leading to growing public enthusiasm and expectation \cite{KoberBagPet2013,RavichandarPolCheBil2020,ChenAbbHuCha2025}, robots remain inherently hazardous machines \cite{YangZhoFenLi2022}. 
As they increasingly operate in close proximity to humans and outside of controlled factory settings, unexpected physical interactions, including potentially harmful collisions, become not just possible but inevitable \cite{SalviniPaeBil2022}.

Apart from unwanted collisions, physical contact is essentially everywhere in desired interactions \cite{SuomalainenKarKyr2022} including kinesthetic teaching \cite{HerschGueCalSyl2008}.
Imagine, e.g., a tennis coach teaching children how to play a forehand, or a musician showing a child how to hold a flute -- this process naturally involves physical contact-based demonstration, often leveraging multiple contacts.
It is obviously essential and highly desirable to be able to physically demonstrate new tasks to robots in the same intuitive and efficient way -- even possibly applying corrections during manipulation.

In a nutshell, for robots, contact detection is as critical as collision avoidance is for autonomous vehicles \cite{HaddadinDeAlb2017,HamidaouiTalLiMid2025}.
Without robust collision handling, the risk of causing harm to humans, equipment, or the environment becomes a serious barrier to the envisioned widespread adoption. 
While the primary goal of every robot autonomy stack has to be to avoid unsafe contacts \cite{SafeeaNetBea2019}, the unpredictability of real-world environments necessitates fail-safe strategies for contact response as a last resort for human injury protection \cite{SalviniPaeBil2022}.

Moreover, also in the absence of accidental collisions, controlling physical contact is the most fundamental part of any robotic operation -- whether for locomotion, manipulation, human-robot interaction, teaching, or environmental exploration \cite{Kumagai2023}. 
Multi-contact estimation, therefore, is not only essential for safety but also for enabling the concurrent execution of a wide range of autonomous capabilities such as manipulation task execution monitoring, dynamic balancing, or compliant interaction. 
Safe and efficient handling of both intended and unintended contacts demands precise, real-time knowledge of the physical interface between the robot and its surroundings.

Given its safety-critical role, a multi-contact estimation system must satisfy a series of stringent performance and synthesis criteria. 
First, it must achieve a level of accuracy sufficient to enable reliable reflexive behaviors under dynamic conditions, such as evading a contact force on the elbow without disturbing the main task executed with the end-effector. 
To facilitate real-time responsiveness and safety, the system has to operate under absolute deterministic high-speed conditions. 
The established state of the art in this context, since the first real-time robot collision detection system from \cite{Haddadin2005}, has become the 1~kHz collision handling loop, which became the industrial standard of contemporary research and commercial robots. 
Robustness to sensor noise and the inherent uncertainties of proprioceptive measurements is essential, ensuring stable performance across a range of operational contexts. 
In order to have any real impact on actual robots in the world, which are currently deployed in masses, the system must also be realizable using only mature, commercially available off-the-shelf technologies compatible with current- and foreseeable next-generation robotic platforms. 
This is because custom-built sensors or interfaces incompatible with current or foreseeable robotic systems typically require one to two decades for certification, rendering them impractical for near-term applications despite their potential long-term impact.
Furthermore, it is imperative that the system resolves all contact scenarios that are theoretically solvable given the available sensor modalities, thereby ensuring maximal applicability and efficiency. 
Finally, to comply with prevailing safety regulations and thus be even eligible to be deployed as a functional safety system, the contact estimation system must be certifiable according to current safety standards, i.e., it must be possible to implement it in functionally safe technology \cite{IEC61508}.


At this point, it comes to mind that artificial tactile skins frequently emerge as a seemingly intuitive and straightforward solution to the problem.
While significant progress has undoubtedly been made in this area \cite{SilveraTawilRyeVel2015,GrossChePozKru2025}, tactile skins still face substantial limitations. 
It remains highly unlikely that they will achieve the maturity, performance, certifiability, cost-effectiveness, and system-level compatibility required for real-world deployment -- challenges that demand a tightly integrated co-design of tactile skins and robotic platforms -- anytime soon.
Notably, and in stark contrast to standard arguments in human-inspired robotics, human skin is not optimized to sense absolute force but rather changes in force \cite{AthensatedtClaSch1982}.

Specifically, high-resolution tactile skins generate vast data volumes, currently still conflicting with the real-time deterministic processing requirements needed for reflexive responses. 
They introduce complex external sensing hardware, increasing system complexity, cost, and the potential for hardware failure and further safety risks. 
Most critically, tactile skins are simply not yet available in technologically mature, certifiable form, making them unsuitable for immediate deployment in safety-sensitive settings for another decade, despite already showcasing promising results.
Therefore, the current systems can only be used for \emph{non} safe operations.

By contrast, proprioceptive force and torque sensors are already embedded in modern robotic systems for control purposes and are available in functionally safe technology. 
Leveraging these existing signals for multi-contact estimation avoids the unnecessary limitations of artificial skins, enabling real-time, certifiable, and cost-effective solutions. 
Furthermore, a reliable proprioceptive method could pave the way for future certification of more complex sensing systems, including synergizing with tactile skins.

A proprioceptive multi-contact estimation method that meets the above requirements would address one of the most urgent unmet needs in robotics today. 
It would provide an immediately deployable, certifiable pathway to safer human-robot coexistence -- finally bridging the gap between research prototypes and real-world deployment.

Despite substantial prior work in this area \cite{IskandarEibAlbDe2021,VorndammeSchHad2017,VorndammeHad2021,ManuelliTed2016}, allowing for multi-contact detection and estimation under certain limitations (see below), the problem remains unsolved. 
A general, robust, and certifiable solution could unlock entirely new markets for robotics, enabling deployment in healthcare, domestic environments, logistics, and beyond. 
Its broad applicability spans essentially all robot types, including humanoids, mobile manipulators, industrial arms, and even space robotics -- making it a foundational technology for the next generation of intelligent, contact-capable machines.

\paragraph*{Problem Statement:}
%
Given the most general articulated tree-structured robot equipped with joint-level proprioceptive state and generalized force sensing (joint positions $\boldsymbol{q}$, joint velocities $\dot{\boldsymbol{q}}$, and generalized joint forces $\boldsymbol{\tau}_\mathrm{J}$) and an arbitrary number of 6-DOF F/T sensors integrated along its kinematic chain, solve the \emph{proprioceptive multi-contact detection and estimation problem}.
The goal is to estimate the full contact state of the robot -- exclusively based on proprioceptive measurements.

The contact state $\boldsymbol{\mathcal{S}}_\mathrm{C}$ is defined as the set of contact triples for every contact $i$ acting on the robot
\begin{equation}
\boldsymbol{\mathcal{S}}_\mathrm{C}:=\left\{ \begin{pmatrix} l_i, & \boldsymbol{p}_i, & \boldsymbol{\mathcal{F}}_{\mathrm{ext},i} \end{pmatrix} \right\}_{i=1,\dots,n_\mathrm{C}},
\label{eq:contact_state}
\end{equation}
where $l_i$ denotes the contacted link, $\boldsymbol{p}_i$ the contact location, $\boldsymbol{\mathcal{F}}_{\mathrm{ext},i}=\begin{pmatrix}\boldsymbol{f}_{\mathrm{ext},i}^\mathrm{T} & \boldsymbol{m}_{\mathrm{ext},i}^\mathrm{T}\end{pmatrix}^\mathrm{T}$ the applied contact wrench consisting of the contact force $\boldsymbol{f}_{\mathrm{ext},i}$ and the contact moment $\boldsymbol{m}_{\mathrm{ext},i}$, and $n_\mathrm{C}$ is the number of contacts.

The problem can formally be subdivided into three tasks.
First, \emph{Contact Detection} answers the question whether any part of the robot is in contact with the environment (binary output per link).
Second, \emph{Contact Isolation} localizes all contact points $\boldsymbol{r}_{C,i}$ at which external forces are applied.
Third, \emph{Contact Identification} quantifies each contact wrench $\boldsymbol{\mathcal{F}}_{\mathrm{ext},i}$ and the corresponding generalized external joint force contribution $\boldsymbol{\tau}_\mathrm{ext}$ \cite{HaddadinDeAlb2017}.

\begin{figure}
	\includegraphics[width=\textwidth]{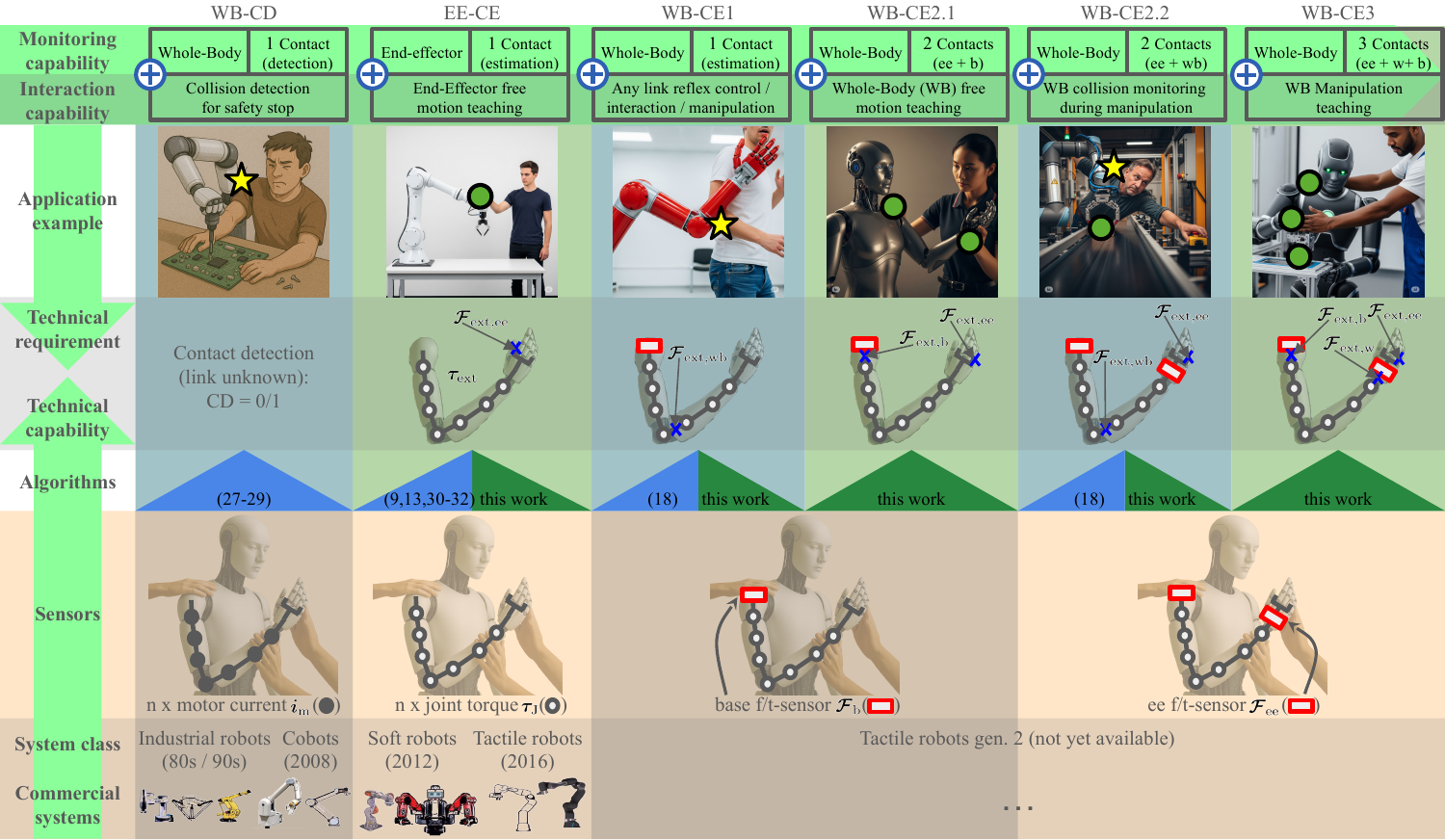}
    \hspace*{1.6cm}
    \begin{minipage}{4.8cm}\centering$\underbrace{\hspace*{\textwidth}}$\\(\textbf{A})\end{minipage}%
    \hspace*{0.3cm}
    \begin{minipage}{9.5cm}\centering$\underbrace{\hspace*{\textwidth}}$\\(\textbf{B})\end{minipage}%
	\caption{\textbf{Evolution of physical interaction capabilities.}
        In the top row, the monitoring capabilities required to achieve various interaction capabilities are presented from left to right in order of increasing complexity and capability. 
        These capabilities are mapped to corresponding technical requirements, which are then associated with current and future robot classes based on their tactile sensing configurations and the algorithms necessary to fully exploit them. 
        The bottom row highlights commercially available systems representative of these robot classes, where applicable.
        (\textbf{A}) Illustrates current generations of robotic systems.
        (\textbf{B}) Depicts envisioned future generations capable of fully leveraging the potential of the proposed approach.
        While the figure primarily focuses on robotic arms, as these represent the most commonly available commercial systems, the outlined capabilities are equally applicable to more complex platforms, such as humanoids.
    }
	\label{fig:technology_roadmap}
\end{figure}

First and foremost, the solution must satisfy the following key requirements: (i) robustness to sensor noise, (ii) scalability to all theoretically solvable multi-contact scenarios, (iii) certifiability under current safety standards, and (iv) compatibility with both current and foreseeable future generations of tactile robots, as illustrated in Fig.~\ref{fig:technology_roadmap}(\textbf{B}).

We assume that the force torque sensors are modeled as non-moving 6-DOF joints according to \cite{IskandarEibAlbDe2021}.
Furthermore, we assume access to an accurate estimate of the generalized external joint forces $\boldsymbol{\tau}_\mathrm{ext}$ -- containing both, the external joint torques and the external wrenches acting on and measured at the sensor frames of embedded F/T sensors and the base (if it is floating) -- summed over all external interactions acting on the robot.

\emph{Remark:} Although the estimation of generalized external joint forces remains an active area of research, it is considered given for the purposes of this work, as commercial high-performance solutions do exist \cite{haddadinParJohGol2022,BischoffKurSchKoe2010}. 
These forces can be computed when the robot possesses the following proprioceptive sensing capabilities:
(i) joint position and velocity sensing in all joints,
(ii) joint torque sensing in all joints,
(iii) base orientation sensing,
(iv) base twist (linear and angular velocity) sensing, and 
(v) an arbitrary number of 6-DOF F/T sensors placed within the kinematic structure.
%
%
Approaches for accurately estimating generalized external joint forces under these assumptions can be found in \cite{DeLucaMat2005,BirjandiKueHad2019,BirjandiKueHad2020} and in our prior work \cite{VorndammeSchHad2017}.

\paragraph*{State of the Art:}
So far, contact detection and estimation has been an active research field for more than three decades now.
Figure~\ref{fig:technology_roadmap} depicts the state of the art in contact detection along with the required sensing setup and algorithms required to perform it.

Figure~\ref{fig:technology_roadmap} (\textbf{A}) corresponds to current robotic systems.
Column WB-CD shows that industrial robots and Cobots leveraged motor current sensing and are limited to collision detection (without contact estimation) along the robot structure \cite{TakakuraMurOhn1989,SuitaYamTsuIma1995,YamadaHirHuaUme1997}.
This was later framed within actuator fault detection \cite{DeLucaMat2003,DeLucaMat2004}. 
The introduction of joint torque sensing together with model-based observer techniques \cite{Haddadin2005} significantly improved contact detection capabilities to identification and collision reflexes \cite{Haddadin2005,DeLucaAlbHadHir2006}.
Subsequently, generalized momentum observers became widely used for detecting external contacts in both rigid and flexible joint robots \cite{HaddadinDeAlb2017} as well as estimating the generalized external joint forces $\boldsymbol{\tau}_\mathrm{ext}$.
This development was an important pillar of soft robots and later tactile robots, which showed force control, collision reflex, and tacile programming capabilities (see Fig.~\ref{fig:technology_roadmap} (\textbf{A}) column EE-CE) \cite{HirzingerSpoAlbHah2002,BischoffKurSchKoe2010,haddadinParJohGol2022,Haddadin2024,KirschnerKarMelHad2025}.

While momentum observers enable estimation of a single external wrench -- typically at the end-effector -- classical 6- and 7-DOF robots without any additional sensors are inherently limited to single-contact scenarios \cite{HaddadinUrbParBur2010} (see Fig.~\ref{fig:technology_roadmap} (\textbf{A}) column EE-CE).
Approaches capable of estimating multiple contacts are still rare and far from the required performance.
Notable efforts include the Contact Particle Filter (CPF) \cite{ManuelliTed2016}, the algorithm from \cite{IskandarEibAlbDe2021} (in the following denoted CDIL-SARA), and our previous work rm-Code \cite{VorndammeHad2021}.
However, each of those works remarked to still fall short of fulfilling key requirements, therefore being unsuitable for providing the crucially needed ability to safely and certifiably handle collisions.


The CPF, while general, is computationally intensive and unsuitable for kHz-rate control loops. 
It is further essentially not certifiable with current methods due to its undeterministic nature.
This also holds for any learning based methods that are thus not discussed any further in this context, as we focus on certifiable solutions.
The CDIL-SARA algorithm is robust but underutilizes sensor information, limiting its scalability to multiple simultaneous contacts. 
Our earlier method, rm-Code, although theoretically general, inherently lacks practical robustness to sensor noise.
This is rooted in the algorithm's iterative nature and in its reliance on sensing alone, without any expectation of potential contacts.

While algorithms are important, it is crucial to understand that the contact monitoring and therefore also the interaction capabilities are mainly limited by the sensing setup, see Fig.~\ref{fig:technology_roadmap}.
Real-world robot sensing capabilities tend to evolve slowly -- often remaining unchanged for decades -- making rapid technological advances unlikely in the near future.
This is because the step from the invention of a sensor in a research lab to a certifiable and commercially available product at scale is large, e.g. when considering that joint torque sensing has taken almost 40 years to become a regularly used commercial sensory robot technology.
It is therefore important for the entire community to understand potential benefits of a particular sensory setup a priori. 

Traditionally, sensors (motor currents and joint torques, see Fig.~\ref{fig:technology_roadmap}) have been added mainly for control purposes and only coincidentally enabled contact detection for the whole structure, with contact estimation capabilities restricted to the end-effector.
However, for many applications, it is highly desirable to estimate contact locations and wrenches across the entire robot structure and to support whole-body teaching -- ideally even in the presence of intentional manipulation forces, as envisioned in Figure~\ref{fig:technology_roadmap} (\textbf{B}).
We therefore advocate a paradigm shift: the future design of robotic sensing configurations should be guided systematically by the desired interaction capabilities that can be deduced from a set of desired canonical use cases. 


This work contributes to that shift by enabling the deduction of required sensing capabilities from a specified tactile objective. 
In addition, our algorithmic framework spans not only across the current robot generations but also fully applies to at least the foreseeable next two generations of tactile robots to come, where the current proprioception standard will be extended by an integrated force/torque sensor in the wrist and one in the base, respectively (see Fig.~\ref{fig:technology_roadmap} (\textbf{B})).
As outlined below, this will enable robots to monitor multi-contact scenarios, especially a set of particularly relevant shoulder, wrist and hand contacts.

However, despite increasing interest in multi-contact estimation, in particular with the recent rise in robot learning and embodied AI \cite{LiuCheBaiLiaLi2025}, to the best of the authors' knowledge, the field lacks standardized benchmarks and publicly available datasets with reproducible ground-truth measurements next to the ignificant gaps in performance and thus relevance. 
Most prior work in contact estimation has relied on visual inspection or heuristic validation, limiting reproducibility and comparability. 
To support algorithm development and evaluation for the fields of physical human-robot interaction (pHRI), whole-body manipulation, and others, datasets with synchronized proprioceptive data, contact locations, and wrenches are essential.
Moreover, certifiable benchmarking procedures, such as those recently introduced for single-contact cases \cite{KirschnerJanManAbd2021}, are needed for broader adoption.

\paragraph*{Contribution:}
Our work addresses the aforementioned fundamental challenges in robot autonomy by introducing three key contributions.
First, a novel algorithm for multi-contact detection and estimation is introduced that operates in real time and relies solely on proprioceptive sensing.
The approach is designed to be compatible with advanced sensory configurations available today in real products and expected in next-generation robots, including 6-DOF F/T sensors integrated into the system.
It fully exploits the informational content inherent in proprioceptive measurements, enabling the resolution of all contact scenarios that are theoretically solvable given a specific sensory setup.
Moreover, the algorithm exhibits superior robustness compared to existing state-of-the-art methods, particularly under conditions of increased contact complexity.
If correctly coupled with state-of-the-art fail-safe safety locking system and functional safety functions of nowadays available robots, the algorithm is certifiable and adheres to safety and reliability standards, which is critical for deployment in safety-sensitive applications under which \emph{any} robot in human environments falls.

Second, we found basic theoretical results regarding the \emph{proprioceptive multi-contact detection and estimation problem}, including the necessary solvability conditions and the possibility of estimating an additional and so far undiscovered torque component compared to existing approaches.

Third, the paper introduces a comprehensive and reproducible methodology for interaction data generation, along with the first associated dataset for the class of tactile robots, i.e., robots with joint torque sensing that reach the performance level specified in \cite{KirschnerKarMelHad2025}.
This dataset includes ground truth contact information obtained via F/T sensors and a Vicon motion capture system, as well as synchronized proprioceptive data from the robot comprising joint positions $\boldsymbol{q}$, velocities $\dot{\boldsymbol{q}}$, and generalized external joint forces $\boldsymbol{\tau}_\mathrm{ext}$.
In total, the dataset comprises 233 high-quality trials that span a wide range of contact scenarios and experimental conditions, thus providing a valuable resource for benchmarking and further research.
This gives the community a systematic approach to extend the database to different poses, robots, robot classes, and motions.



%
Our work enables current and future robotic systems to fully exploit their interaction capabilities based on their individual sensing configurations -- crucially, in a certifiable manner. 
For present-day soft and tactile robots \cite{BischoffKurSchKoe2010,haddadinParJohGol2022,Haddadin2024}, the approach facilitates \emph{end-effector free motion teaching} as well as reliable \emph{end-effector interaction force estimation}. 
In the case of future second-generation tactile robots (of which the first tactile platforms have been recently presented \cite{IskandarEibAlbDe2021}) that incorporate a base-mounted F/T sensor, the methodology supports \emph{any-link reflex control} alongside \emph{whole-body free motion teaching}.
When an additional F/T sensor is integrated at the wrist, the system's functionality further extends to include \emph{whole-body collision monitoring during manipulation} tasks, as well as comprehensive \emph{whole-body manipulation teaching}.
Furthermore, the experimental framework introduced here establishes the first systematic foundation for future certification procedures.

In summary, we discovered the first robust and certifiable approach for real-time multi-contact detection, thus paving the way for safe and effective manipulation, physical human-robot interaction, task-level monitoring, locomotion, balance control, reflexive behaviors, and multi-priority control in both current and next-generation robotic systems, ranging from basic manipulators to dexterous hand-arm systems and humanoids.

\subsection*{Results}
\begin{figure}
	\centering
	\includegraphics[width=\textwidth]{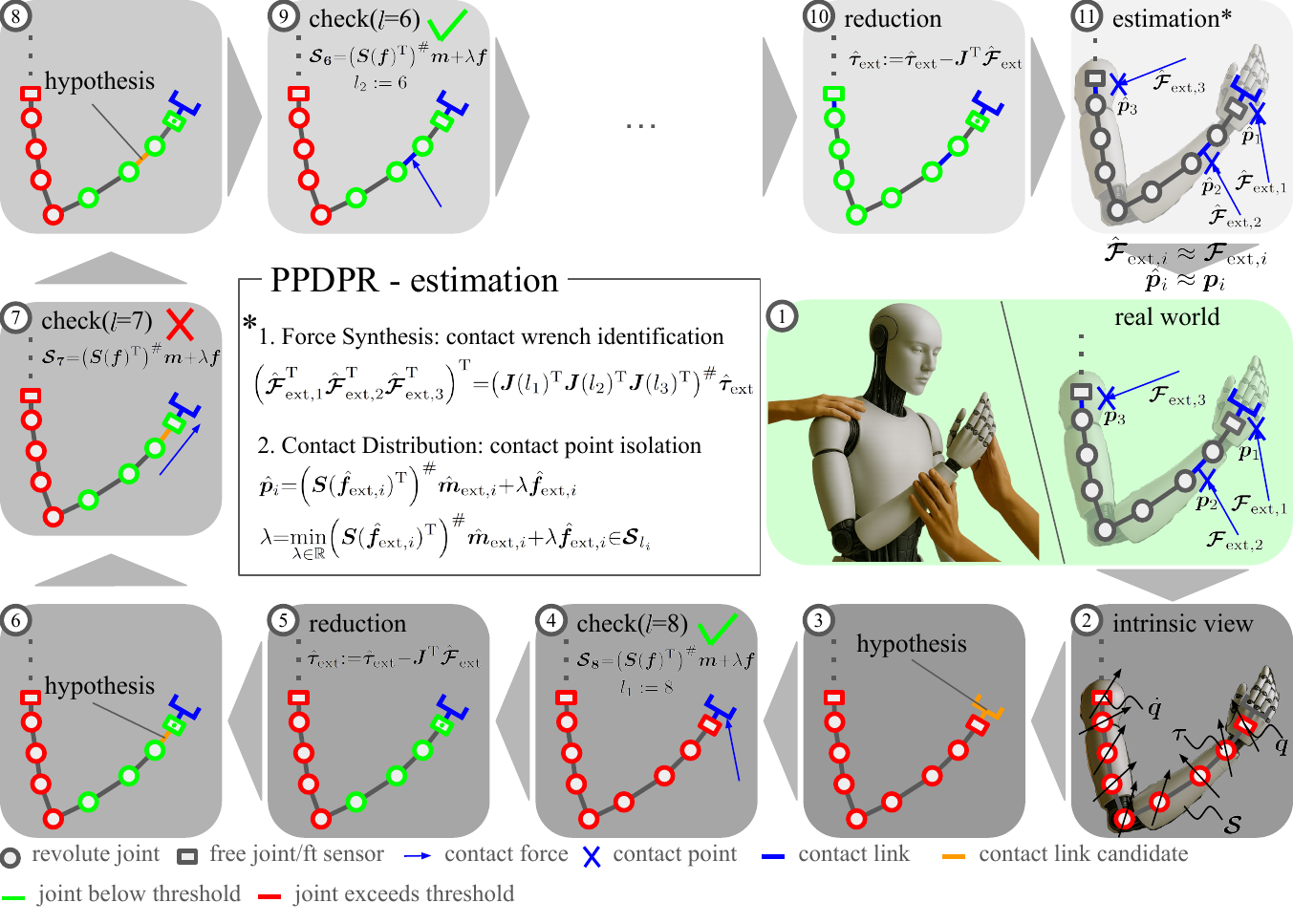} 
	\caption{\textbf{Algorithm PPDPR overview.}
        General workflow of the proposed algorithm and key equations employed for a robot arm as part of a humanoid interfacing with the torso via a 6-DOF F/T sensor. 
        Contact points are denoted by $\boldsymbol{p}_i$, and the corresponding contact wrenches by $\boldsymbol{\mathcal{F}}_{\mathrm{ext},i}$. 
        The robot measures joint positions $\boldsymbol{q}$, joint velocities $\dot{\boldsymbol{q}}$, and estimates generalized external joint forces $\boldsymbol{\tau}_\mathrm{ext}$. 
        The robot also maintains knowledge of its surface geometry $\boldsymbol{\mathcal{S}}$, where index $i$ refers to the surface of link $i$ only. 
        Contact links $l_i$ are validated by intersecting the force line of action, given by $\left(\boldsymbol{S}(\boldsymbol{f})^\mathrm{T}\right)^\#\boldsymbol{m} + \lambda \boldsymbol{f}$, with the corresponding link surface $\boldsymbol{\mathcal{S}}_{l_i}$. 
        The Jacobians $\boldsymbol{J}(l_i)$ associated with the verified contact links are employed to estimate the contact wrenches 
        $\boldsymbol{\mathcal{F}}_{\mathrm{ext},i} = \begin{pmatrix} \boldsymbol{f}_{\mathrm{ext},i}^\mathrm{T} & \boldsymbol{m}_{\mathrm{ext},i}^\mathrm{T} \end{pmatrix}^\mathrm{T}$, 
        and the resulting force lines of action are further intersected with the contact link geometry to determine the final contact location.
        }
	\label{fig:algorithm_overview}
\end{figure}
\paragraph*{Certifiable multi-contact detection and estimation algorithm:}
Figure~\ref{fig:algorithm_overview} illustrates the core concept of our algorithm: \textit{Proprioceptive Multi-Contact Estimation via \underline{P}hysically \underline{P}lausible \underline{D}istal-to-\underline{P}roximal \underline{R}ecursion} (PPDPR) that enables all tactile capabilities in Fig.~\ref{fig:technology_roadmap}. 
The example shows a 7-DOF humanoid robot arm equipped with two 6-DOF F/T sensors -- one at the base and one at the wrist. 
These sensors are modeled as floating joints, following the approach in \cite{IskandarEibAlbDe2021}.
Note that for the sake of simplicity and without loss of generality, the hand is treated as a rigid body. 
However, hand joints can be integrated equivalently. 

The goal of PPDPR is to estimate the contact state $\boldsymbol{\mathcal{S}}_\mathrm{C}$ from proprioceptive measurements alone -- joint positions $\boldsymbol{q}$, velocities $\dot{\boldsymbol{q}}$, generalized external joint forces $\boldsymbol{\tau}_\mathrm{ext}$ -- in conjunction with the known robot surface geometry $\boldsymbol{\mathcal{S}}$.
The algorithm operates in two principal stages. 
Given an estimate $\hat{\boldsymbol{\tau}}_\mathrm{ext}$ of the generalized external joint forces
the algorithm performs a distal-to-proximal recursion to identify physically plausible candidate contact links. 
This procedure can be fully parallelized across all branches that are connected via a F/T sensor, i.e., arms, hands, legs, etc..
Starting from the most distal link (end-effector, finger, hand, foot, toe), it proceeds sequentially toward the base, evaluating each link for the presence of external contact (No. 3,6,8).
At every link, a candidate contact wrench $\boldsymbol{\mathcal{F}}_\mathrm{ext}$ is inferred (No. 4,7,9) based on a reduced subset of information extracted from $\hat{\boldsymbol{\tau}}_\mathrm{ext}$ (see Supplementary Material).
Assuming the contact consists of a pure force, the associated force line of action is computed.
If this line intersects the geometric surface of the link under consideration, the contact is validated (No. 4,9); otherwise, it is rejected (No. 7).
Upon validation, the corresponding wrench is removed from $\hat{\boldsymbol{\tau}}_\mathrm{ext}$ to isolate remaining contributions (No. 5,10), and the recursion proceeds to the next proximal link.

In the final stage (No. 11), once all candidate links have been processed, a stacked Jacobian matrix is constructed for the validated contact links. 
This matrix is used to jointly estimate all contact wrenches using the complete sensor information. 
Final contact positions are then refined by intersecting the previously computed force lines of action with the respective link surfaces, selecting the geometrically consistent solutions that correspond to pushing forces.

For the example shown in Fig.~\ref{fig:algorithm_overview}, the contact at the end-effector is correctly isolated, while the previous, non-contact link yields no intersection, validating the absence of contact. 
Upon reaching the base, all contacts are found, and their corresponding wrenches and locations are estimated.
Importantly, the ability to solve for all real contacts depends on the specific sensor configuration (see \textbf{Solvability analysis} for details).

To the best of the authors' knowledge, this is the first multi-contact detection and estimation algorithm that is certifiable, robust, and capable of resolving all theoretically solvable multi-contact scenarios in real time using proprioceptive sensing alone and is applicable for the current and next generations of tactile robots, see Fig.~\ref{fig:technology_roadmap} (\textbf{B}). 
Its certifiability is supported by several key characteristics. 
First, the generalized external joint forces $\boldsymbol{\tau}_\mathrm{ext}$ can be reliably estimated within a bounded time window using redundant sensing modalities.
Second, the processes of contact detection and wrench estimation are architecturally modular and functionally decoupled.
Third, the algorithm and the accompanying safety concept (see \textbf{Safety concept}) rely solely on well-established analytical models, avoiding any data-driven learning components or optimization-based procedures, and require only standard off-the-shelf commercial safety technology.
This results in low computational complexity and ensures deterministic runtime behavior.
These characteristics represent critical prerequisites for certification.

\paragraph*{Solvability conditions and torque estimation:}
A contact situation is fully defined by the set of links that experience contacts.
A contact situation is considered solvable if arbitrary contact forces and arbitrary contact locations on the respective links can be inferred from the generalized external contact forces and the robot geometry.

\emph{Definition:} Let $\boldsymbol{\mathcal{L}}$ denote the set of all links in the extended robot model \cite{IskandarEibAlbDe2021}. 
The set of all possible contact configurations is
\begin{equation}
\boldsymbol{\mathcal{CS}}=\left\{\begin{pmatrix} l_1,&\dots,&l_{n_C}\end{pmatrix} \;\middle|\; n_C\in \mathbb{N},\; l_i\in\boldsymbol{\mathcal{L}} \right\}\;.
\end{equation}
The robot perceives contacts through the generalized external force vector $\boldsymbol{\tau}_\mathrm{ext}$ that is connected to the contact wrenches through
\begin{equation}
\boldsymbol{\tau}_\mathrm{ext} = 
\underbrace{
\begin{pmatrix}
\boldsymbol{J}^\mathrm{T}(l_1) & \dots & \boldsymbol{J}^\mathrm{T}(l_{n_C})
\end{pmatrix}
}_{\boldsymbol{J}_\mathrm{tot}}
\begin{pmatrix}
\boldsymbol{\mathcal{F}}_{\mathrm{ext},1,B}^\mathrm{T} & \dots & \boldsymbol{\mathcal{F}}_{\mathrm{ext},n_C,B}^\mathrm{T}
\end{pmatrix}^\mathrm{T}\;.
\end{equation}
A contact configuration is defined solvable if and only if $\boldsymbol{J}_\mathrm{tot}$ has full rank, i.e.,
\begin{equation}
\setlength\arraycolsep{2pt}
\boldsymbol{\mathcal{SCS}}=\left\{
c\in\boldsymbol{\mathcal{CS}} \;\middle|\;
\operatorname{rank}\left(
\begin{pmatrix}
\boldsymbol{J}(l_1) & \dots & \boldsymbol{J}(l_{n_C})
\end{pmatrix}
\right)=6n_C
\right\}\;.
\label{eqn:solvability}
\end{equation}
The contact locations are then inferred by intersecting the force line of action that can be computed from the estimated external wrench with the robot geometry.

The two necessary solvability conditions of the \emph{proprioceptive multi-contact detection and estimation problem} are as follows.
First, the total number of rows in the combined Jacobian $\boldsymbol{J}_\mathrm{tot}$ must be no less than $6n_C$ to ensure that a sufficient amount of information is available to uniquely identify all contact wrenches.
Second, in cases where $n$ contact points share a preceding kinematic chain, the system must additionally provide at least $6(n - 1)$ rows of mutually unshared joints (for details see \textbf{Solvability analysis}).

In order to compute the force line of action from the estimated contact wrench, it is commonly assumed that $\boldsymbol{m}_\mathrm{ext} = \boldsymbol{0}$.
In this work, we are able to relax this strict assumption to the weaker condition
\begin{equation}
\boldsymbol{m}_\mathrm{ext}\times\boldsymbol{f}_\mathrm{ext}=\boldsymbol{0}\;.
\end{equation}
This allows for the presence of torsional moments aligned with the direction of the contact force -- such as those encountered when applying torque to a screw using a screwdriver -- without impairing the accuracy of contact localization (for details see \textbf{Single contact estimation}).


\paragraph*{Multi-contact benchmarking:}
\begin{figure}
\centering
    \begin{minipage}{0.24\textwidth}
        \centering
    	\includegraphics[width=\textwidth]{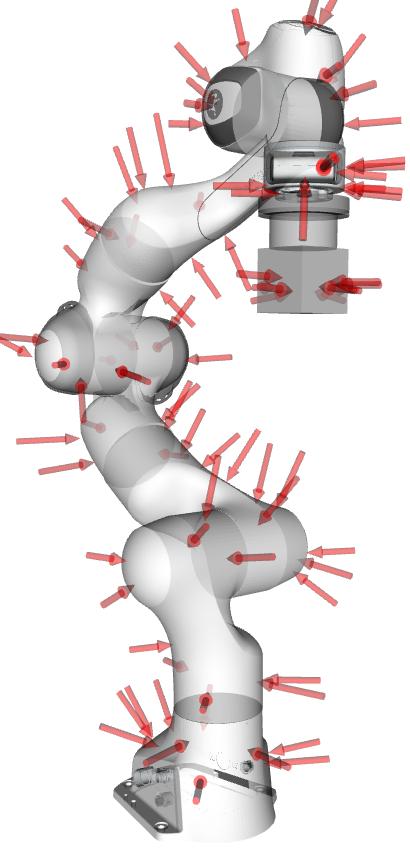}
        (\textbf{A})
    \end{minipage}%
    \hspace*{-2ex}$+$\hfill
    \begin{minipage}{0.24\textwidth}
        \centering
    	\includegraphics[width=\textwidth]{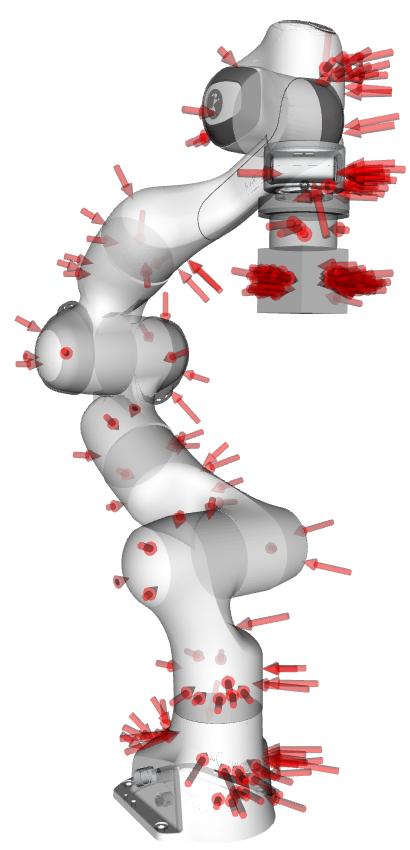}
        (\textbf{B})
    \end{minipage}%
    \hspace*{-2ex}$+$\hfill
    \begin{minipage}{0.24\textwidth}
        \centering
    	\includegraphics[width=\textwidth]{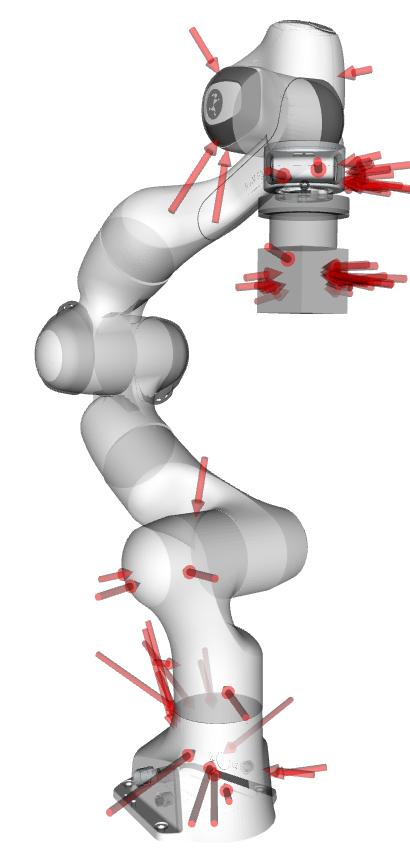}
        (\textbf{C})
    \end{minipage}%
    \hspace*{-2ex}$=$\hfill
    \begin{minipage}{0.24\textwidth}
        \centering
    	\includegraphics[width=\textwidth]{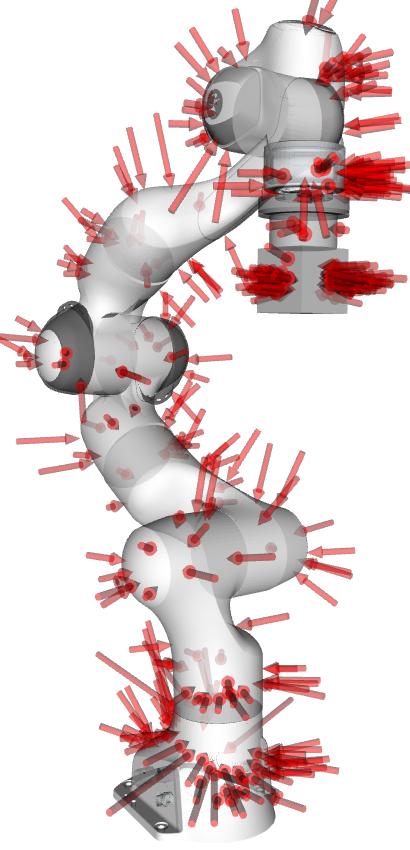}
        (\textbf{D})
    \end{minipage}%
	\caption{\textbf{Multi-contact benchmarking dataset.}
        The red arrows are the recorded ground truth wrenches over all valid static trials.
        (\textbf{A}) Contact situations with one contact.  
        (\textbf{B}) Contact situations with two contacts.  
        (\textbf{C}) Contact situations with three contacts.
        (\textbf{D}) All collected contact situations.
        For the single contact case, the wrenches are distributed evenly across the robot links. 
        For the two contact case, the wrenches concentrate primarily on the cube, the first two robot links, and the last two robot links, as solvable two-contact configurations typically involve either the cube plus another link, or one link from the first two and one from the last two. 
        For three contacts, solvable configurations are restricted to one contact on the cube and one on each of the first two and last two robot links, leaving, in this case, the intermediate links free from contacts.
        Note that forces are naturally tending to be oriented orthogonally to the robot surface due to the curvature; however, as can be seen above, friction allows for deviation from this principle.
        }
	\label{fig:distribution}
\end{figure}

A diverse range of trial types was successfully executed to evaluate the system's performance. 
In total, 576{,}603 data points were recorded, of which 362{,}581 include at least one contact event.
A total of 211 trials involved static contacts, during which the robot remained stationary while maintaining contact for extended durations.
These trials systematically covered all theoretically solvable contact scenarios, as analyzed in \textbf{Solvability analysis}.
In addition, 4 dynamic contact trials were conducted, wherein the robot remained stationary but experienced brief, impact-based contact events.
A further 18 trials involved scenarios where the robot moved while making or maintaining contact, thereby introducing motion-induced variability.
Finally, 12 static trials were deliberately designed to be unsolvable, involving contact configurations that are theoretically intractable given the available sensor setup.
The distribution of contact wrenches over the robot surface for all valid static trials is depicted in Fig.~\ref{fig:distribution}.

The static trials provide the highest level of data consistency and can be evaluated without requiring a dynamic model. 
In these trials, the generalized external torque may be estimated by subtracting the baseline measurements recorded prior to contact initiation.
Consequently, static trials serve as the primary basis for comparing the performance of the different algorithms.
In contrast, the dynamic and moving trials introduce increased noise and model inaccuracies, enabling evaluation of algorithm robustness under more realistic and challenging conditions. 
Finally, the unsolvable trials may be used to assess the algorithms' error handling capabilities in situations that are theoretically unsolvable.
This dataset allows other researchers to objectively compare their algorithms
to our results and allows seamless extension and generalization for the community. 

\paragraph*{Comparison of PPDPR with State-of-the-Art Methods:}

\begin{figure}
\centering
    \begin{minipage}{0.49\textwidth}
        \centering
    	\includegraphics[width=\textwidth]{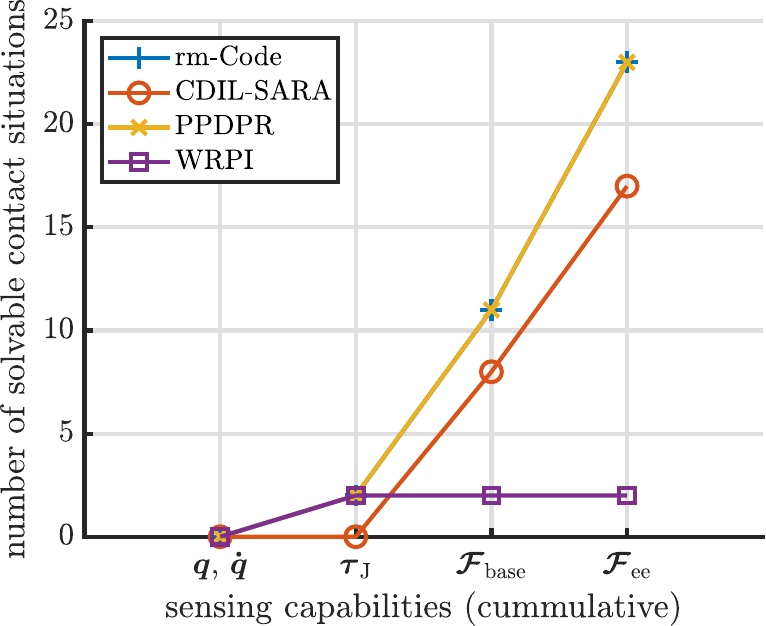}
        (\textbf{A})
    \end{minipage}%
    \hfill
    \begin{minipage}{0.49\textwidth}
        \centering
    	\includegraphics[width=\textwidth]{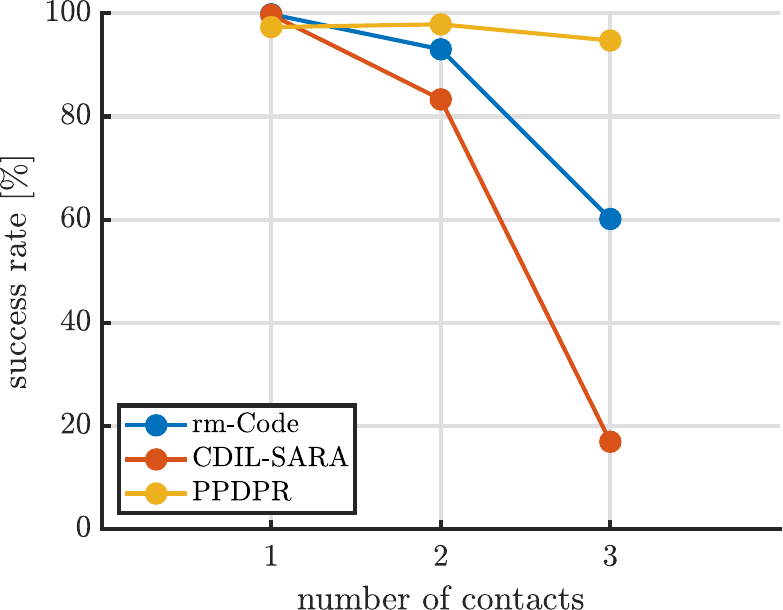}
        (\textbf{B})
    \end{minipage}%
	\caption{\textbf{Comparison of performance between PPDPR and state of the art.}
        (\textbf{A}) Depicts the number of contact scenarios that are theoretically solvable for rm-Code \cite{VorndammeHad2021}, PPDPR, CDIL-SARA \cite{IskandarEibAlbDe2021}, and the wrist-referenced pseudo-inverse (WRPI) \cite{HaddadinDeAlb2017} for a 7-DOF robot arm, given different sensor measurement configurations. 
        The sensors shown on the x-axis are interpreted cumulatively.
        The sensing configurations correspond from left to right to the columns WB-CD, EE-CE, WB-CE1/WB-CE2.1, and WB-CE2.2/WB-CE3 in Fig.~\ref{fig:technology_roadmap}, respectively.
        (\textbf{B}) Illustrates the mean success rate across trials from the evaluation data set with one, two, and three simultaneous contacts for rm-Code, PPDPR, and CDIL-SARA.
        }
	\label{fig:comparison}
\end{figure}

Figure~\ref{fig:comparison} depicts a comparison of the proposed PPDPR algorithm against the two leading proprioceptive, real-time, multi-contact estimation algorithms: rm-Code \cite{VorndammeHad2021} and CDIL-SARA \cite{IskandarEibAlbDe2021}.
Learning based methods have not been considered in this context, as they are so far limited to mere contact detection \cite{ParkKimParPar2021,ParkParYooPar2022,CzubenkoKow2021} or offer only limited contact estimation capabilities for a single contact only \cite{MinWanLiu2019}.

Figure~\ref{fig:comparison}~(\textbf{A}) illustrates the number of contact scenarios that are theoretically solvable under varying sensor configurations. 
The configurations are cumulative from left to right, with sensing setup sophistication, see Fig.~\ref{fig:technology_roadmap}. 
In contrast to CDIL-SARA -- which is limited to cases solvable solely with F/T sensor data, resulting in fewer overall solvable scenarios -- both rm-Code and PPDPR are capable of resolving the full set of solvable contacts for each sensor setup. 

Figure~\ref{fig:comparison}~(\textbf{B}) shows the empirical success rate of each algorithm on solvable static contact trials, plotted as a function of the number of simultaneous contact points -- providing a measure of algorithm robustness.
A single data point is considered to be handled successfully, if the algorithm was able to either find all and only the correct contact links -- ensuring an optimal solution for rm-Code and PPDPR -- or if all estimated wrenches $\hat{\boldsymbol{\mathcal{F}}}_{\mathrm{ext},i} = \begin{pmatrix} \boldsymbol{f}_{\mathrm{ext},i}^\mathrm{T} & \boldsymbol{m}_{\mathrm{ext},i}^\mathrm{T}\end{pmatrix}^\mathrm{T}$ and the corresponding ground truth wrenches $\boldsymbol{\mathcal{F}}_{\mathrm{gt},i} = \begin{pmatrix} \boldsymbol{f}_{\mathrm{gt},i}^\mathrm{T} & \boldsymbol{m}_{\mathrm{gt},i}^\mathrm{T}\end{pmatrix}^\mathrm{T}$ fulfill the conditions
\begin{equation}
\begin{split}
&||\boldsymbol{f}_{\mathrm{ext},i}-\boldsymbol{f}_{\mathrm{gt},i}|| < F_\mathrm{crit},\quad \text{if}~||\boldsymbol{f}_{\mathrm{gt},i}|| < F_\mathrm{crit};\\
    &((||\boldsymbol{f}_{\mathrm{ext},i}-\boldsymbol{f}_{\mathrm{gt},i}|| < F_\mathrm{crit}~\lor~(||\boldsymbol{f}_{\mathrm{ext},i}|| - ||\boldsymbol{f}_{\mathrm{gt},i}||)/||\boldsymbol{f}_{\mathrm{gt},i}|| < e_\mathrm{F,max})\\
    &\land~\arccos(\boldsymbol{f}_{\mathrm{ext},i}^\mathrm{T} \boldsymbol{f}_{\mathrm{gt},i}/(||\boldsymbol{f}_{\mathrm{ext},i}||\cdot||\boldsymbol{f}_{\mathrm{gt},i}||)) < e_\mathrm{rot,max}\\
    &\land~ ||\boldsymbol{m}_{\mathrm{gt},i}(||\boldsymbol{f}_{\mathrm{ext},i}||/||\boldsymbol{f}_{\mathrm{gt},i}||)-\boldsymbol{m}_{\mathrm{ext},i}||/||\boldsymbol{f}_{\mathrm{ext},i}|| < e_\mathrm{pos,max}),\quad \text{otherwise.}\label{eqn:cond}
\end{split}
\end{equation}
In this experiment, the target sensitivity is 10~N (in the optimal case, all forces above $F_\mathrm{crit}$ are estimated with the required precision), and the other thresholds represent the 90th percentile of the respective metric for all contacts in static solvable consistent trials for the optimal solution.
This results in condition (\ref{eqn:cond}) line one assuring that the absolute vector difference to forces below $F_\mathrm{crit}=10~\mathrm{N}$ is within $F_\mathrm{crit}$.
Line two requires that forces above that threshold are estimated with $e_\mathrm{F,max}=0.26$ relative precision or a vector difference of absolute force below $F_\mathrm{crit}$.
Line three states that the deviation in force direction has to be below $e_\mathrm{rot,max}=7.79^\circ$, and line four ensures that the position deviation is below $e_\mathrm{pos,max}=0.075~\mathrm{m}$.

Rm-Code \cite{VorndammeHad2021} achieves the highest accuracy in single-contact scenarios of 99.8~\%.
CDIL-SARA has the second-highest success rate for the one-contact case with 99.7~\% and maintains a strong performance in two-contact cases, despite being unable to solve 28.7~\% of them.
While the success rate over all conducted two-contact trials is 83.3~\%, it is 99.7~\% if we restrict the dataset to two-contact cases that the CDIL-SARA algorithm can theoretically solve.
However, its performance drops sharply with increasing contact complexity, reaching 99.7~\% for one contact, 83.3~\% for two contacts, and 16.9~\% for three contacts.
The success in three-contact situations is possible although the algorithm outputs a maximum of two contact wrenches because forces below 10~N do not have to be estimated for success due to condition (\ref{eqn:cond}) line one, i.e., the successful cases are those where the third contact is initiated or starts fading and the other two are estimated correctly within the limits.
Rm-Code exhibits better scalability, achieving 99.8~\% for one contact, 93.0~\% for two, and 60.1~\% for three contacts.
In contrast, PPDPR demonstrates consistently high performance regardless of contact complexity: 97.3~\% for one contact, 97.9~\% for two contacts, and 94.7~\% for three contacts.
The reason for the slight advantages of the other approaches over PPDPR in one contact cases is due to the fact that, for one contact, the delayed detection of contacts is generally not critical, and the expectation on the contact introduces an additional source of error (although very small, at least in the conducted experiments).
For multiple contacts, where delayed detection quickly becomes critical, the benefit of avoiding it by applying the expectation is much greater than its potential for error.

\textbf{Overall}, PPDPR achieves the highest average success rate (97.3~\%/97.9~\%/94.7~\%) over all static trials, outperforming rm-Code (99.8~\%/93.0~\%/60.1~\%) and CDIL-SARA (99.7~\%/83.3~\%/16.9~\%) \cite{IskandarEibAlbDe2021}. 
It is important to note that CDIL-SARA \cite{IskandarEibAlbDe2021} is inherently limited to 76.8~\% of all contact configurations due to its reliance on F/T sensors alone (plus the edge cases mentioned above), making its performance within its solvable domain still noteworthy.
The main reason behind no algorithm achieving 100~\% success rate for all conducted trials is the induced observer delay.
While for most cases the metrics in (\ref{eqn:cond}) line 2-4 remain within reasonable bounds, they can grow larger during the dynamic phase of impact when the contact is initiated or removed.
In extreme cases, errors of up to 35.1~N (\ref{eqn:cond}) line one, 25.7 (\ref{eqn:cond}) line two, 174.8$^\circ$ (\ref{eqn:cond}) line three, and 6.3~m (\ref{eqn:cond}) line four have been observed for the optimal solution, making it impossible to find a solution within the required limits.
Finally, some of the failure cases in PPDPR could be avoided at the cost of increasing the computational load, for more details on this see below \textbf{Discussion}.


\subsection*{Discussion}
In this work, we introduced PPDPR, the first certifiable, real-time algorithm for multi-contact detection and estimation in tree-structured robots depending on proprioception only. 
The proposed method was evaluated against state-of-the-art proprioceptive multi-contact estimation algorithms in what, to the best of our knowledge, constitutes the first real-world experimental benchmark with ground truth recordings of contact events.
PPDPR addresses the \emph{proprioceptive multi-contact detection and estimation problem}, a critical challenge for equipping any current and future robots with advanced tactile capabilities -- such as \emph{whole-body collision monitoring during manipulation} tasks.
This capability is central to \emph{any} robot operating in the real world.

The proposed technology endows current and future robotic systems with certified, safe collision-handling capabilities, transforming them from inherently hazardous machines into safe, everyday assistants.
This steep change enables the next generation of tactile robots to achieve the capabilities outlined in Fig.~\ref{fig:technology_roadmap}, including \emph{whole-body free motion and manipulation teaching}, as well as \emph{whole-body contact monitoring}, even during manipulation tasks.

This development significantly broadens the application domain of robotic systems, enabling their safe deployment in environments that were previously inaccessible due to long-standing and well-rationalized safety concerns.
With whole-body collision handling capabilities during manipulation, robots could, for instance, safely assist patients in nursing homes who have limited mobility, ensuring the safety of the process via reliably detecting and managing potentially harmful collisions.
Furthermore, through \emph{whole-body manipulation teaching}, see Fig.~\ref{fig:technology_roadmap}, care workers could intuitively adapt robotic skills to the specific needs and configurations of individual nursing homes -- for example, by demonstrating how to stock shelves with bed sheets or organize medication supplies in environments initially unknown to the robot.
This enables robots to safely assist in medical care, rehab, and nursing home contexts.

The largest future application domain of tactile robots is household robotics. 
\emph{Whole-body collision monitoring} enables safe human-robot collaboration in shared workspaces, such as jointly loading a dishwasher, by reliably detecting and handling unintended contacts between the robot arm and the human partner.
Moreover, the ability to personalize robotic behavior through \emph{whole-body teaching} significantly enhances the robot's utility, allowing users to adapt skills to the unique layout and requirements of their individual household environments.

Until now, there has been no systematic method to determine whether a robot's sensory architecture is capable of performing a specific targeted tactile function, such as, e.g., performing \emph{whole-body collision estimation during manipulation}.
The techniques introduced in the solvability analysis provide a principled framework to answer this question, thereby supporting the proposed paradigm shift toward tactile capability-driven robot design and development instead of the usual laborious empirical and expert-driven approach.

Furthermore, previous collision estimation algorithms were often evaluated objectively in simulation, primarily due to the lack of suitable experimental data and the complexity involved in designing and executing real-world trials.
However, contact interactions are notoriously difficult to simulate with high fidelity.
The dataset made available to the community in this work addresses this gap by providing high-quality, real-robot data for a state-of-the-art robotic reference platform \cite{haddadinParJohGol2022}, thereby enabling the development and rigorous evaluation of collision estimation algorithms under realistic conditions.
The dataset, though based on a single robot, can train and validate learning-based approaches to contact estimation. 
Its insights generalize to any robot equipped with joint-torque or F/T sensors, with applications ranging from factory automation to household and care-assistance robots.
PPDPR substantially advances the state of the art in proprioceptive multi-contact estimation towards accurate, certifiable, real-time multi-contact estimation based on proprioceptive sensing alone; however, it still exhibits several limitations.
Like all algorithms based solely on proprioceptive sensing, PPDPR is fundamentally constrained to identifying a maximum of one contact per link and one contact per 6 degrees of freedom (DOF) in the extended model, i.e., one contact per 6 sensed forces and torques.
This number could be further increased by augmenting the algorithm with a tactile skin that provides precise contact locations.
Depending on the assumptions made, the algorithm is capable of estimating one contact per three degrees of freedom (DOF) under the assumption $\boldsymbol{m}_\mathrm{ext} = 0$, or one contact per four DOF if the assumption $\boldsymbol{m}_\mathrm{ext} \times \boldsymbol{f}_\mathrm{ext} = 0$ is applied.

Furthermore, successful estimation requires a minimum spatial separation between contact points 
(see \textbf{Solvability analysis})%
, limiting applicability in scenarios with closely spaced contacts. 
While distinguishing multiple simultaneous contacts on the same link may not always be essential, inadequate spacing between contacts can compromise observability. 
This limitation could only be overcome by equipping each joint with high-resolution 6-DOF F/T sensing, which would eliminate the ambiguity entirely -- a perfectly reasonable assumption to exist in robotic systems at some point in the future.

\begin{figure}
\centering
    \begin{minipage}{0.32\textwidth}
        \centering
    	\includegraphics[width=\textwidth]{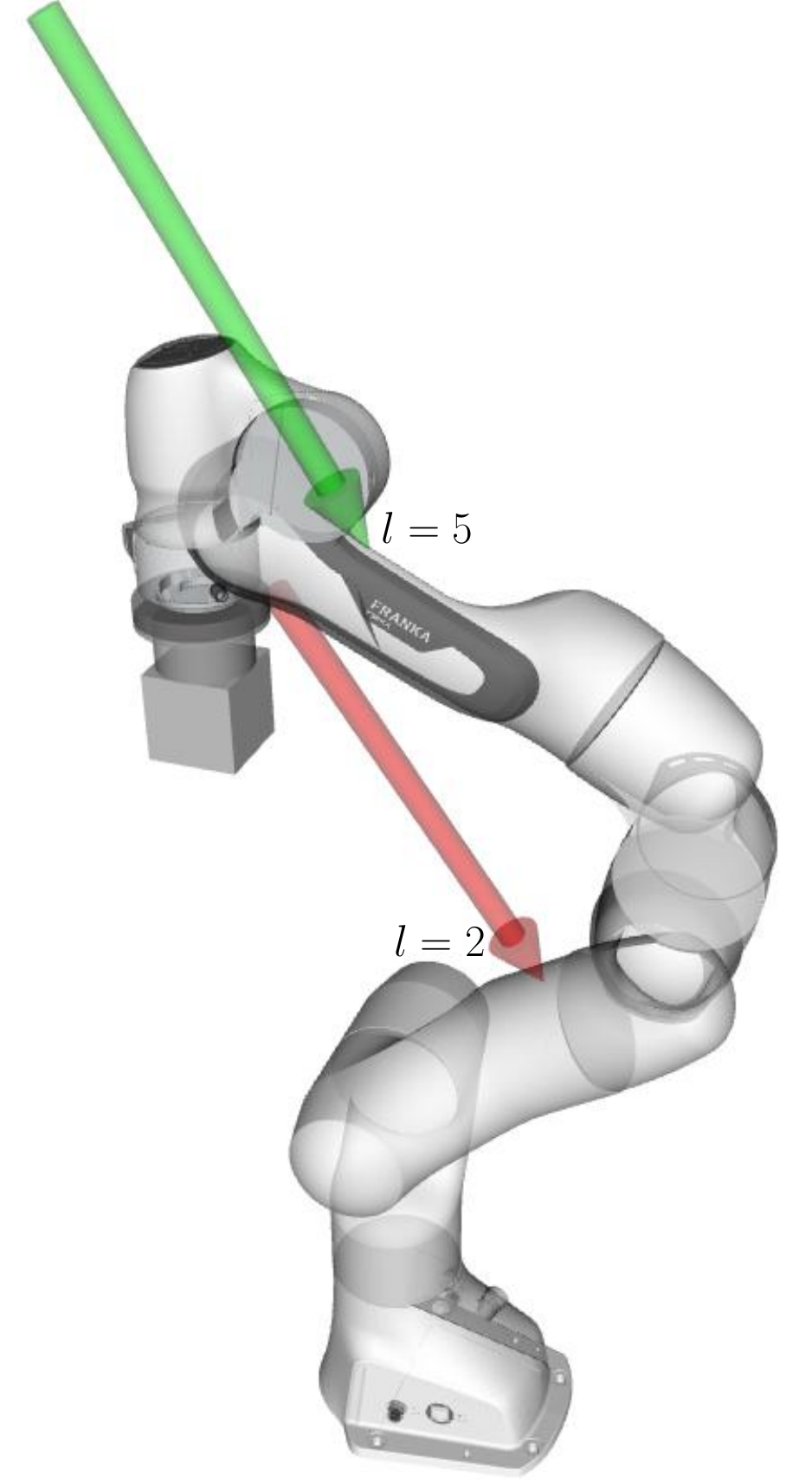}
        (\textbf{A})
    \end{minipage}%
    \hfill
    \begin{minipage}{0.32\textwidth}
        \centering
    	\includegraphics[width=\textwidth]{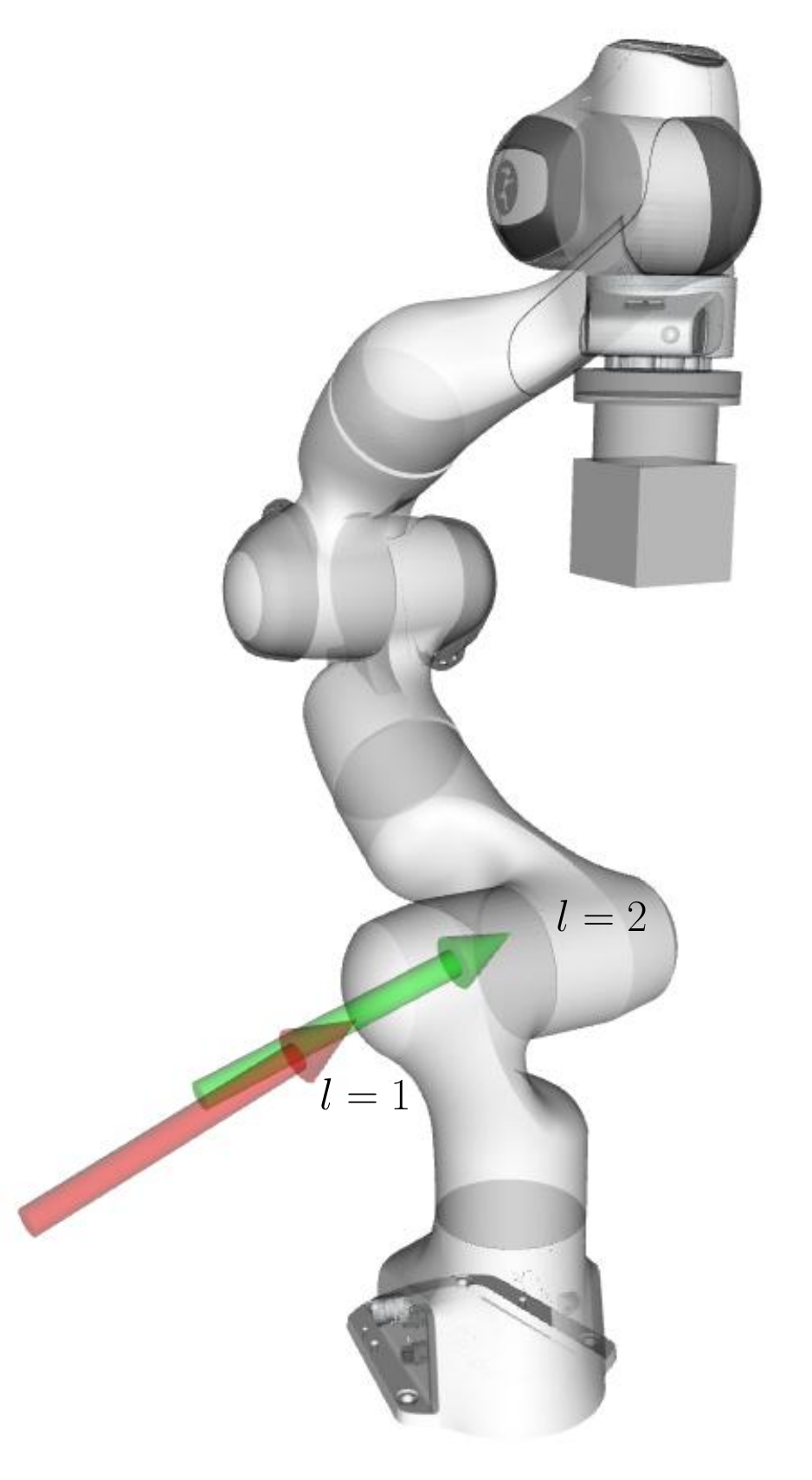}
        (\textbf{B})
    \end{minipage}%
    \hfill
    \begin{minipage}{0.32\textwidth}
        \centering
    	\includegraphics[width=\textwidth]{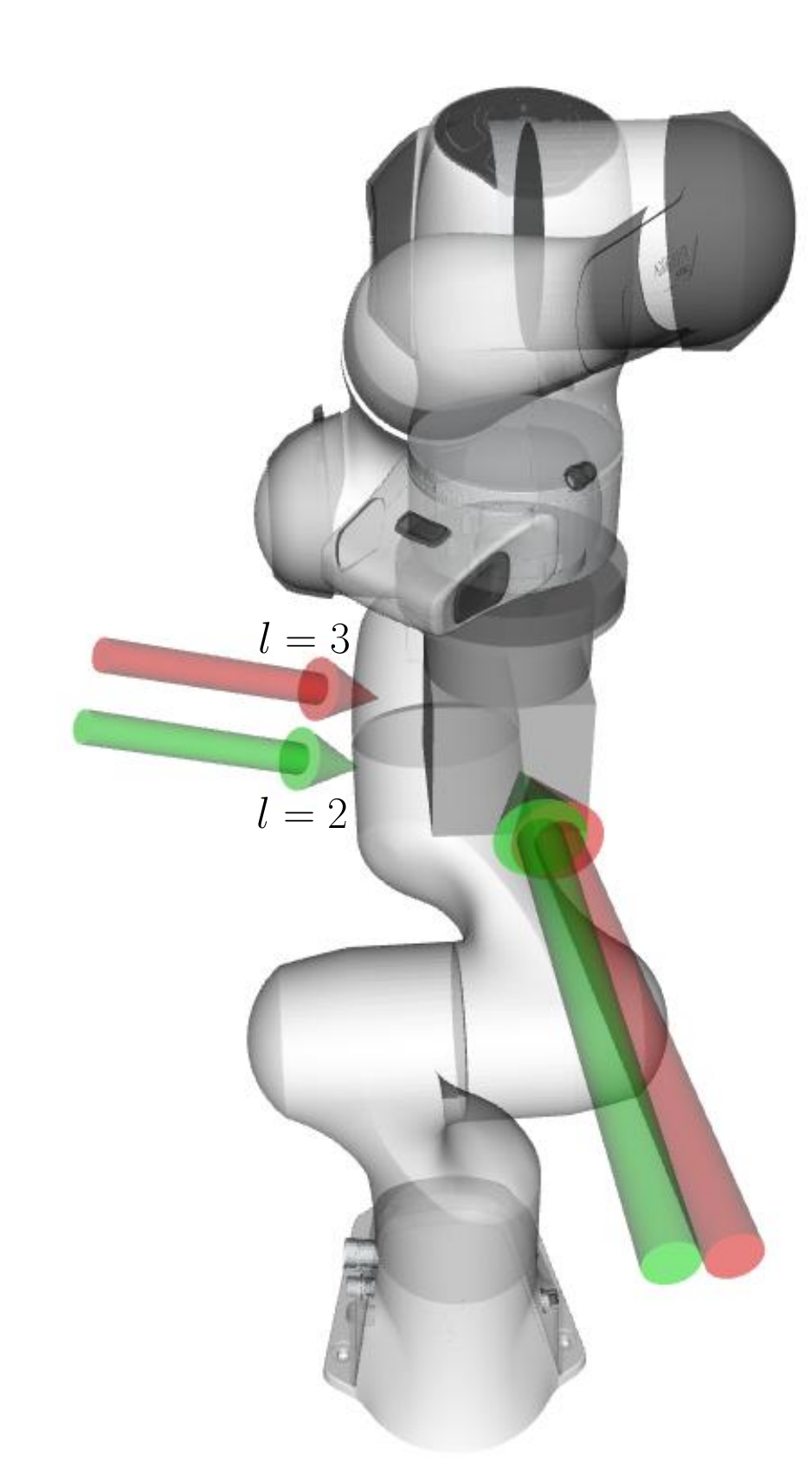}
        (\textbf{C})
    \end{minipage}%
	\caption{\textbf{Visualization off PPDPR failure cases.}
        Red arrows show ground truth contact wrenches, green arrows show the solution provided by PPDPR.
        (\textbf{A}) The contact was prematurely detected (at link 5) because the force line of action intersects a distal link as well, but the force does not generate significant torque on the joints in between (joints 3-5).  
        (\textbf{B}) The link preceding (link 1) the actual contact (link 2) is identified. 
        This case can be filtered out by verifying that the intersection point is on the robot surface.  
        (\textbf{C}) A contact located near the border between two links (links 2 and 3) is incorrectly assigned to the wrong link (link 2).
        This can possibly prevent the detection of contacts close to the base if the detected link is closer to the base than the actual contact link.
        }
	\label{fig:failure}
\end{figure}

In addition to these fundamental observability constraints, PPDPR occasionally fails to correctly resolve contact situations that are, in theory, solvable. 
A common failure mode arises when the estimated force line of action intersects multiple links without generating significant torques in the joints distal to the true contact point (see Fig.~\ref{fig:failure} \textbf{A}).
Many of those false positives involve the link immediately distal to the actual contact link and could be mitigated by verifying whether the intersection truly lies on the robot's surface (Fig.~\ref{fig:failure} \textbf{B}).
One might assume a pure robot surface model could prevent this issue, but that is not the case.
Beyond the first invalid intersection with the closed link geometry, a second valid intersection with the robot surface often occurs, making the situation undetectable without computing the intersection points or at least the intersection direction.

Another failure mode occurs when contacts are located near link boundaries. 
In such cases, even small errors in contact localization -- caused by sensor noise -- can result in attributing the contact to the incorrect link (Fig.~\ref{fig:failure} \textbf{C}). 
While such misclassification itself is minor, it can impede the identification of more proximal contacts, which can become critical. 
The integration of binary contact sensors or artificial skins capable of identifying which links are in physical contact with the environment could address this limitation. 
Moreover, such additional sensing would simplify the algorithm with minimal surface information only, reducing computational complexity by eliminating the need for iterative link-level contact isolation.
These failures and the aforementioned discrepancy in the observer in highly dynamic situations result in a success rate below 100~\%, which, in theory, could challenge the certifiability of the approach. 
This can be circumvented by embedding the algorithm into a multi-layered safety concept (see \textbf{Safety concept}).

Finally, while the experimental validation demonstrates the algorithm's robustness on a representative platform and provides valuable insights into contact-rich scenarios, the experiments are still limited to a single robotic system type and a single robot pose.
We intentionally chose the most adopted robot reference platform \cite{haddadinParJohGol2022} for our experiments to enable a broad range of researchers to directly reproduce our results.
Nonetheless, in the future we intend to adopt our experimental approach to a wider variety of robotic platforms -- such as other manipulators, hand-arm systems, dual-arm systems, or even full humanoids -- and poses.
While extending the results to multiple robot poses is desirable, it is important to note that the method itself is largely independent of the specific pose, except in cases of singular or near-singular configurations, which can introduce numerical instabilities.

\subsection*{Materials and methods}
This section presents the experimental setup and procedure, an analysis of the principal solvability conditions of the \emph{proprioceptive multi-contact detection and estimation problem}, and the PPDPR algorithm \cite{data} itself.
\subsubsection*{Experiments}
The objective of the conducted experiments was to generate a dataset comprising proprioceptive measurements of contact events, accompanied by ground truth data for both the contact wrenches and the corresponding contact locations. 
To this end, we employed the experimental setup detailed in \textbf{Setup} and followed the procedure outlined in \textbf{Experimental procedure}. 
Data quality was maximized through kinematic calibration and dynamic identification as described in \textbf{Identification}, followed by post-processing steps to synchronize data streams from robot and ground truth sensors (see \textbf{Data processing}). 
The methodology for data evaluation, which led to the results presented in \textbf{Results}, is discussed in \textbf{Evaluation}.
We thereby created -- to the best of the authors' knowledge -- the first reproducible multi-contact event data collection procedure for acquiring both proprioceptive signals and ground truth measurements.

\paragraph*{Setup:}

\begin{figure}
    \centering
    \includegraphics[width=\textwidth]{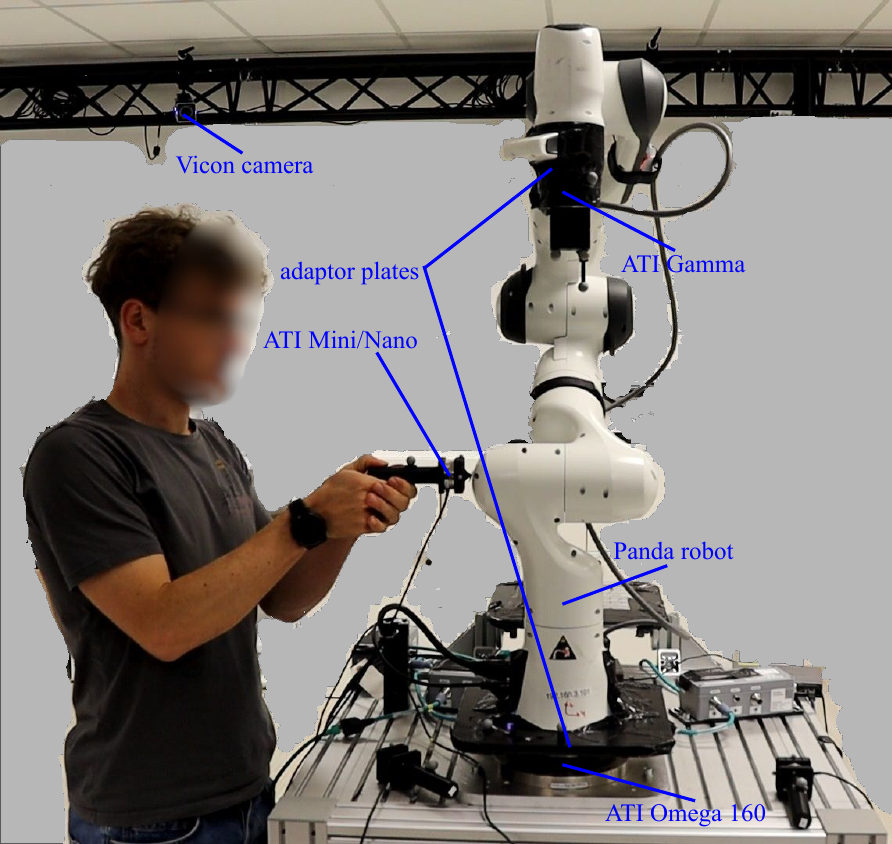}
    \caption{\textbf{Experimental setup.} 
    The robot is mounted on an ATI Omega 160 6-DOF F/T sensor, while an ATI Gamma 6-DOF F/T sensor is installed at the end-effector. 
    Applied forces are measured using ATI Mini and Nano sensors.
    }
    \label{fig:setup}
\end{figure}

Figure~\ref{fig:setup} depicts the experimental setup used to collect the evaluation dataset. 
A seven-degree-of-freedom joint torque controlled Franka Emika Panda robot is mounted on an ATI Omega 160 6-DOF F/T sensor using an adapter plate. 
An additional ATI Gamma 6-DOF F/T sensor is mounted on the robot flange for wrist F/T measurement. 
Ground-truth contact wrenches are measured using ATI Mini and Nano sensors. 
The VICON system, visible in the background, tracks reflective markers placed on the robot and ground-truth sensors. 
The relative positions between markers and contact points are known from CAD models of the sensor tips.

Robot data -- joint positions $\boldsymbol{q}$, velocities $\dot{\boldsymbol{q}}$, generalized external joint forces $\boldsymbol{\tau}_J$, and wrenches at the base $\boldsymbol{\mathcal{F}}_\mathrm{b}$ and end-effector $\boldsymbol{\mathcal{F}}_\mathrm{ee}$ -- was recorded at 1~kHz in the robot controller. 
VICON data was streamed over the network at 100~Hz from a Windows PC. 
Ground-truth sensors were polled asynchronously at 1~kHz. 
Upon receiving a VICON frame, the most recent ground-truth measurements were associated with it.

\paragraph*{Experimental procedure:}
Before each trial, the robot was positioned at the chosen reference configuration $\boldsymbol{q}=\begin{pmatrix}0 & -1 & 0 & -2 & 0 & 1 & 0\end{pmatrix}^\mathrm{T}$.  
This configuration was selected because it is free of kinematic singularities and places the robot’s center of mass approximately above the center of the base sensor.
All recordings began with the robot in a contact-free state, with ground truth sensors positioned close to the planned contact location. 
During a trial, the robot was pushed using the ground-truth sensors (see Fig.~\ref{fig:setup}) without changing their orientation. 
This step is critical because the mounted tip introduces a gravitational load, which is compensated by zeroing the sensor signal at the beginning of each recording.

Initial experiments focused on static contacts. 
Forces were applied and held for a few seconds before being removed. 
Each solvable contact configuration was recorded with ten different combinations of contact wrenches and positions -- covering 9 single-contact, 11 dual-contact, and 3 triple-contact scenarios.
Further experiments involved dynamic contacts -- short, impulsive force applications -- and contact scenarios during robot motion.

\paragraph*{Identification:}
To improve measurement precision, the robot was calibrated both kinematically and dynamically. Kinematic calibration was performed using Kalibrot \cite{CursiBaiKorPet2021} with the VICON system as a reference, and dynamic identification followed the approach described in \cite{TroebingerNacCheSad2023}. 
This process reduced the maximum kinematic error from 6.7~mm to 4.5~mm and the mean kinematic error from 3~mm to 1.3~mm.

For dynamic identification, the F/T sensors were modeled as fixed 6-DOF joints, as described in \cite{IskandarEibAlbDe2021}.
The original kinematic model was used, as additional non-zero terms in the calibrated model strained the symbolic computation system beyond its limits -- while not significantly influencing the dynamics.

\paragraph*{Data processing:}
Data processing was performed in MATLAB. 
Occasionally, the VICON system misidentified sensor marker sets, requiring manual correction to ensure consistent ground-truth data. 
While shadowing was minimized during trials, some frames still lacked complete marker visibility. 
Missing marker data was linearly interpolated, followed by temporal interpolation to align all signals at 1~kHz.

Sensor and robot frames were computed at each time step from the marker data and used to express all wrenches in a common world frame defined by the VICON system. 
Synchronization between VICON and robot data was then performed based on the correlation of external forces. 
The external force measured at the base had the first element subtracted to estimate the external force, and the ground truth data was used to calculate the overall external forces acting on the robot as well.
The delay between robot and VICON signals was determined using MATLAB’s \verb|finddelay| function. 
The VICON data was shifted accordingly to ensure temporal alignment.

If a trial contained multiple contact events, it was segmented by thresholding the force magnitude from any ground-truth sensor at 3~N. 
A trial segment started 400 samples before and ended 400 samples after the contact. 
Ground-truth sensor data was re-zeroed before each new contact segment, and world-frame forces were recomputed. 
Temporal alignment was refined per segment as before.

Data consistency was validated by comparing the estimated external wrench at the base \mbox{$\boldsymbol{\mathcal{F}}_\mathrm{ext,base} = \begin{pmatrix}\boldsymbol{f}_\mathrm{ext,base}^\mathrm{T} & \boldsymbol{m}_\mathrm{ext,base}^\mathrm{T}\end{pmatrix}^\mathrm{T}$} with the sum of ground-truth forces
\begin{equation}
    \boldsymbol{\mathcal{F}}_\mathrm{sum}=\begin{pmatrix}\boldsymbol{f}_\mathrm{sum}^\mathrm{T} & \boldsymbol{m}_\mathrm{sum}^\mathrm{T}\end{pmatrix}^\mathrm{T}:=\begin{pmatrix}\sum_{i=1}^3 \boldsymbol{f}_i^\mathrm{T} & \sum_{i=1}^3 \boldsymbol{m}_i^\mathrm{T} + (\boldsymbol{r}_i\times \boldsymbol{f}_i)^\mathrm{T}\end{pmatrix}^\mathrm{T}\;,
\end{equation}
where $\boldsymbol{f}_i$, $\boldsymbol{m}_i$, and $\boldsymbol{r}_i$ denote the ground truth force, moment, and contact location expressed in and with respect to the robot base frame.
Specifically, the mean relative error was computed over the top 70~\% of force values above 5~N, to focus on phases of steady force application and significant force
\begin{equation}
    e:=\mathop{\operatorname{mean}}\limits_{||\boldsymbol{f}_\mathrm{sum}(t)|| > f_\mathrm{lim}}\left(\frac{\boldsymbol{f}_\mathrm{sum}(t)-\boldsymbol{f}_\mathrm{ext,base}(t)}{\boldsymbol{f}_\mathrm{sum}(t)}\right)\;.
\end{equation}
Above, $f_\mathrm{lim}:=\operatorname{prctile}(\boldsymbol{f}_\mathrm{sum,5}(t), 30)$ is the thirtieth percentile of all entries $\boldsymbol{f}_\mathrm{sum}(t)$ that have a euclidian norm greater then 5~N.
Trials with errors above 15~\% were discarded. 
Of 239 static trials, 28 were removed due to late recording starts or unintentional disturbances (e.g., contact of the operator with the robot cable or marker shadowing).

A generalized momentum-based disturbance observer, incorporating the identified dynamic model including the fixed joints for the F/T sensors, was employed to compute the generalized external torque, which serves as input to the contact estimation algorithms.
All algorithms were then run offline to avoid delays during data acquisition and ensure optimal data quality.

\paragraph*{Evaluation:}
Algorithm performance was assessed using success rate described in \textbf{Comparison of PPDPR with State-of-the-Art Methods}.
To aggregate results across contact complexities, the mean success rate was computed for each configuration and averaged across all trials. 
The final results are presented in Fig.~\ref{fig:comparison}~(\textbf{B}).

\subsubsection*{Solvability analysis}
Subsequent analysis introduces the conditions under which the \emph{proprioceptive multi-contact detection and estimation problem} is theoretically solvable. 
The concept of the information matrix provides structural insight into the problem and serves as a foundation for deriving the solvability conditions.
The details on the used model can be found in (Supplementary Text).

\paragraph*{Information matrix:}
\label{sec:I6_plus}

The \emph{information matrix} $\boldsymbol{I}(l)$ for a link $l$ in the extended model (i.e. the model with F/T sensors modeled as 6-DOF joints) is defined as
\begin{equation}
\boldsymbol{I}(l) := \boldsymbol{J}_{l}(B)^\mathrm{T}
\end{equation}
where $\boldsymbol{J}_{l}(B)$ denotes the contact Jacobian of link $l$ with respect to a contact point located at the base. 

Let $n$ be the number of joints in the extended model, with joints indexed from $0$ to $n$, where joint $0$ is the free-floating 6-DOF joint (or the F/T sensor) connecting the robot base to the world frame. 
The information matrix $\boldsymbol{I}(l)$ satisfies the following relation:
\begin{equation}
\begin{split}
\boldsymbol{\tau}_\mathrm{ext}&=\underbrace{\begin{pmatrix}\boldsymbol{i}_0(l)^\mathrm{T} & \dots & \boldsymbol{i}_{n}(l)^\mathrm{T}\end{pmatrix}^\mathrm{T}}_{\boldsymbol{I}(l)}\boldsymbol{\mathcal{F}}_{\mathrm{ext},B}\;,
\end{split}
\label{eqn:information_matrix}
\end{equation}
where $\boldsymbol{\mathcal{F}}_{\mathrm{ext},B}$ is the external contact wrench expressed in the base frame, and $\boldsymbol{i}_j(l)$ denotes the contribution of the $j$-th joint to the Jacobian of link $l$.

The contact wrench at a contact point $C$ on contact link $l \in \{1,\dots,n+1\}$ is related to the wrench in the base frame by
\begin{equation}
\boldsymbol{\mathcal{F}}_{\mathrm{ext},B} = 
\begin{pmatrix}
\boldsymbol{I}_3 & \boldsymbol{0}\\
\boldsymbol{S}(\boldsymbol{r}_{BC}) & \boldsymbol{I}_3
\end{pmatrix}
\boldsymbol{\mathcal{F}}_{\mathrm{ext},C}\;,
\end{equation}
where $\boldsymbol{S}(\boldsymbol{r}_{BC})\in\boldsymbol{SO}_3$ is the skew-symmetric matrix representing the cross product with the position vector from the base to the contact point.
This formulation yields two principal advantages.
First, the Jacobian matrix must be computed only once per joint, irrespective of the specific contact location.
This significantly enhances computational efficiency, particularly in scenarios involving multiple simultaneous contacts.
Second, the structural characteristics of the underlying identification problem become more transparent, which in turn facilitates the derivation of explicit solvability conditions.


\emph{Remark:} While the robot base does not belong to any link other than itself, it is common practice to compute the body Jacobian at arbitrary points -- e.g., the origin of a Denavit–Hartenberg (DH) frame -- regardless of whether these points lie on the physical link.

\paragraph*{Solvability Conditions:}
%
Consider the situation described in the \textbf{Problem statement}, where $n_C$ contacts occur at locations $C_1,\dots,C_{n_C}$, producing corresponding wrenches $\boldsymbol{\mathcal{F}}_{\mathrm{ext},1},\dots,\boldsymbol{\mathcal{F}}_{\mathrm{ext},n_C}$ on links $l_1,\dots,l_{n_C}$, respectively. 
The measured generalized external joint forces $\boldsymbol{\tau}_\mathrm{ext}$ relate to the contact wrenches as
{\small
\begin{equation}
\boldsymbol{\tau}_\mathrm{ext} = \underbrace{\begin{pmatrix}\boldsymbol{I}(l_1) & \dots & \boldsymbol{I}(l_{n_C})\end{pmatrix}}_{\boldsymbol{I}_\mathrm{tot}} \begin{pmatrix}\boldsymbol{\mathcal{F}}_{\mathrm{ext},1,B}^\mathrm{T} & \dots & \boldsymbol{\mathcal{F}}_{\mathrm{ext},n_C,B}^\mathrm{T}\end{pmatrix}^\mathrm{T}\;.
\end{equation}}%
From a mathematical perspective, the contact isolation and identification problem is solvable if and only if the matrix $\boldsymbol{I}_\mathrm{tot}$ has full column rank.

Assuming contacts are ordered according to the ascending index of their associated contact links, $\boldsymbol{I}_\mathrm{tot}$ takes the following block structure:
\begin{equation}
\boldsymbol{I}_\mathrm{tot}=\begin{pmatrix}
\boldsymbol{B}_0 & \dots      & \dots      & \dots  & \boldsymbol{B}_0\vphantom{\vdots}\\
\boldsymbol{B}_{1,1}^\mathrm{s} & \boldsymbol{B}_{1,2}^\mathrm{s} & \dots      & \dots  & \boldsymbol{B}_{1,n_C}^\mathrm{s}\vphantom{\vdots}\\
\boldsymbol{B}_{1}^\mathrm{i} & \boldsymbol{0}   & \dots      & \dots  & \boldsymbol{0}\vphantom{\vdots}\\
\boldsymbol{0}   & \boldsymbol{B}_{2,2}^\mathrm{s}   & \boldsymbol{B}_{2,3}^\mathrm{s} & \dots  & \boldsymbol{B}_{2,n_C}^\mathrm{s}\vphantom{\vdots}\\
\boldsymbol{0}   & \boldsymbol{B}_{2}^\mathrm{i}   & \boldsymbol{0} & \dots  & \boldsymbol{0}\vphantom{\vdots}\\
\vdots   & \ddots     & \ddots     & \ddots & \vdots\\
\vdots   & \ddots     & \ddots     & \boldsymbol{B}_{{n_C}-1}^\mathrm{i} & \boldsymbol{0}\vphantom{\vdots}\\
\boldsymbol{0}   & \dots      & \dots      & \boldsymbol{0} & \boldsymbol{B}_{n_C}^\mathrm{i}\vphantom{\vdots}
\end{pmatrix}\;.
\end{equation}
Here, $\boldsymbol{B}_j^\mathrm{i}$ denotes the information uniquely attributable to contact $j$, and $\boldsymbol{B}_{i,j}^\mathrm{s}$ represents information shared between contact $i$ and contact $j$. 
The shared block structure satisfies:
\begin{equation}
\boldsymbol{B}^\mathrm{s}_{i,j}=\begin{cases}\boldsymbol{B}^\mathrm{s}_{i,i}, & \text{if information is shared with contact  }j\\\boldsymbol{0}, & \text{if not.}
\end{cases}
\end{equation}
Two contacts are said to share information if they influence at least one common joint, i.e., if their respective kinematic chains to the base overlap. 
Except for $\boldsymbol{B}_0$ (representing the base), all other blocks may be of zero dimension, depending on the robot structure and contact configuration.

\emph{Example:} Consider a humanoid robot with the pelvis as the base and joints in the back.
If contacts occur at the hands and feet, the unique blocks $\boldsymbol{B}^\mathrm{i}_1$, $\boldsymbol{B}^\mathrm{i}_2$, $\boldsymbol{B}^\mathrm{i}_3$, and $\boldsymbol{B}^\mathrm{i}_4$ could represent the left leg, right leg, left arm, and right arm, respectively.
In this case, only the contacts at the hands (left and right arms) share information through the back joints, i.e., $\boldsymbol{B}_{3,3}^\mathrm{s} = \boldsymbol{B}_{3,4}^\mathrm{s}$.

This structure imposes two necessary conditions for the solvability of the identification problem. 
First, the total number of rows in the information matrix $\boldsymbol{I}_\mathrm{tot}$ must be no less than $6n_C$, thereby ensuring that a sufficient amount of information is available to uniquely identify all contact wrenches.
Second, in cases where $n$ contact points share identical information content, the system must additionally provide at least $6(n - 1)$ rows of mutually unshared, or independent, information.

%
The first condition arises from the condition that the column rank equals row rank and therefore the number of rows must be no less than the number of columns for $\boldsymbol{I}_\mathrm{tot}$ to attain full column rank.
The second condition reflects that additional contacts cannot compensate for lack of information in a subgroup of contacts. 
When all contacts in a group share the same information, its combined contribution is limited to a maximum of 6 independent rows as the shared information has at most 6 independent columns.
Therefore, the remaining required information must be provided by the non-shared blocks. 
Notably, this implies that two contacts must be separated by at least six joints or an interposed F/T sensor to ensure distinguishability. 
Consequently, any two contacts on the same link cannot be uniquely identified using only generalized external torque information.
While necessary, these conditions are not sufficient, as rank deficiencies may still arise due to kinematic singularities.

\subsubsection*{Proprioceptive Multi-Contact Estimation via Physically Plausible Distal-to-Proximal Recursion}
This section presents the methodology underlying the proposed PPDPR algorithm, which addresses the outlined problem in an intuitive and structured manner. 
The approach generalizes prior methods developed for single-contact isolation and identification to accommodate multi-contact scenarios. 
A pseudo-code formulation is provided in the last subsection.

\paragraph*{Single contact estimation:}
To address the outlined problem, we first consider the case of a single contact, before generalizing the approach to multiple simultaneous contacts.
In a single contact scenario, assuming the contact point $C$ is known a priori, the external wrench $\boldsymbol{\mathcal{F}}_\mathrm{ext}$ can be recovered directly from the generalized external joint forces $\boldsymbol{\tau}_\mathrm{ext}$ using the Moore–Penrose pseudoinverse of the transposed contact Jacobian \cite{HaddadinAlbHir2009}:

\begin{equation}
\boldsymbol{\mathcal{F}}_{\mathrm{ext}}=\left(\boldsymbol{J}_{i}(C)^\mathrm{T}\right)^\#\boldsymbol{\tau}_\mathrm{ext}=\left(\boldsymbol{J}_i^\mathrm{T}\boldsymbol{J}(i,C)^\mathrm{T}\right)^\#\boldsymbol{\tau}_\mathrm{ext}\;.
\end{equation}
However, since the exact contact location is generally unknown, prior work has leveraged the fact that external contacts generate torques only in the joints located between the contact point and the base \cite{HaddadinDeAlb2017}. 
Building on this principle, prior work \cite{VorndammeSchHad2017,HaddadinDeAlb2017} proposed a structured procedure for isolating the contact link, i.e., performing contact detection.
The process begins by estimating the contact link as the one connected to the most distal joint at which a non-zero external torque is observed.
Once the candidate link is identified, the corresponding wrench $\boldsymbol{\mathcal{F}}_i$ acting at the origin of link $i$ -- located immediately downstream of joint $i$ -- is computed using the relation
\begin{equation}
\boldsymbol{\mathcal{F}}_i = (\boldsymbol{J}_i^\mathrm{T})^\# \boldsymbol{\tau}_\mathrm{ext}\;,
\label{eqn:F_i}
\end{equation}
where $(\boldsymbol{J}^\mathrm{T}_i)^\#$ denotes the pseudoinverse of the transposed geometric Jacobian associated with link $i$.
Subsequently, the external wrench $\boldsymbol{\mathcal{F}}_\mathrm{ext}$ is inferred from $\boldsymbol{\mathcal{F}}_i$ via the relation
\begin{equation}
\boldsymbol{\mathcal{F}}_i=\begin{pmatrix}\boldsymbol{f}_i\\\boldsymbol{m}_i\end{pmatrix}=\underbrace{\begin{pmatrix}\boldsymbol{I}_3&\boldsymbol{0}\\\boldsymbol{S}(\boldsymbol{r}_{i,C})&\boldsymbol{I}_3\end{pmatrix}}_{\boldsymbol{J}(i,C)^\mathrm{T}}\underbrace{\begin{pmatrix}\boldsymbol{f}_\mathrm{ext}\\\boldsymbol{m}_\mathrm{ext}\end{pmatrix}}_{\boldsymbol{\mathcal{F}}_\mathrm{ext}}\;,
\label{eqn:link_wrench_ext_wrench}
\end{equation}
where it is commonly assumed that $\boldsymbol{m}_\mathrm{ext} = \boldsymbol{0}$, resulting in the estimate $\hat{\boldsymbol{\mathcal{F}}}_\mathrm{ext} = \begin{pmatrix} \boldsymbol{f}_i^\mathrm{T} & \boldsymbol{0} \end{pmatrix}^\mathrm{T}$.

To determine the location of the contact, the force line of action is computed and intersected with the robot's geometric model. 
This line is derived from Equation~\ref{eqn:link_wrench_ext_wrench} and is expressed as
\begin{equation}
\boldsymbol{r}=\left(\boldsymbol{S}(\boldsymbol{f}_i)^\mathrm{T}\right)^\#\boldsymbol{m}_i+\lambda\boldsymbol{f}_i,\quad \lambda\in\mathbb{R}\;,
\label{eqn:line_of_force_action}
\end{equation}
where $\lambda$ parametrizes the line along the direction of the force vector $\boldsymbol{f}_i$.

In this work, as stated before, we extend prior formulations by relaxing the strict assumption $\boldsymbol{m}_\mathrm{ext} = \boldsymbol{0}$ to the weaker condition:
\begin{equation}
\boldsymbol{m}_\mathrm{ext}\times\boldsymbol{f}_\mathrm{ext}=\boldsymbol{0}\;.
\end{equation}
%
This generalization is justified by observing that any torque component aligned with $\boldsymbol{f}_i$ lies in the nullspace of $\left(\boldsymbol{S}^\mathrm{T}(\boldsymbol{f}_i)\right)^\#$ and thus does not affect the computation of the contact point via Equation~\ref{eqn:line_of_force_action}. 
Accordingly, the torsional moment $\boldsymbol{m}_t$ can be estimated by projecting $\boldsymbol{m}_i$ orthogonally onto $\boldsymbol{f}_i$:

\begin{equation}
\boldsymbol{m}_t=p_{\boldsymbol{f}_i}(\boldsymbol{m}_i)=\frac{\boldsymbol{m}^\mathrm{T}_i\boldsymbol{f}_i}{\boldsymbol{f}^\mathrm{T}_i\boldsymbol{f}_i}\boldsymbol{f}_i\;.
\label{eqn:torsional_moment_projection}
\end{equation}
\paragraph*{Multi contact estimation:}
In multi-contact scenarios, we extend the single-contact approach by stacking the Jacobians of the respective contact links $i_1, \dots, i_n$ corresponding to the $n$ contact points $C_1, \dots, C_n$. 
The contact wrenches in the local link frames can then be identified using the pseudoinverse:
\begin{equation}
\begin{pmatrix}\boldsymbol{\mathcal{F}}^\mathrm{T}_{i_1} & \dots & \boldsymbol{\mathcal{F}}^\mathrm{T}_{i_n}\end{pmatrix}^\mathrm{T}=\begin{pmatrix}\boldsymbol{J}^\mathrm{T}_{i_1} & \dots & \boldsymbol{J}^\mathrm{T}_{i_n}\end{pmatrix}^\#\boldsymbol{\tau}_\mathrm{ext}\;.
\label{eqn:full_ident_iso}
\end{equation}
However, unlike in the single-contact case, the identification of contact links becomes nontrivial due to potential multiple contacts occurring along the same kinematic chain.

\begin{figure}
	\centering
	\includegraphics[width=0.3\textwidth]{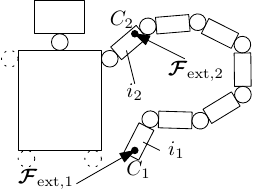}
	\caption{\textbf{Schematic sketch of contact situation with contacts at the hand and shoulder.}}
	\label{fig:contact_situation}
\end{figure}

Consider, for example, the configuration illustrated in Fig.~\ref{fig:contact_situation}, where contact occurs both at the hand (link $i_1$, point $C_1$, wrench $\boldsymbol{\mathcal{F}}_{\mathrm{ext},1}$) and the shoulder (link $i_2$, point $C_2$, wrench $\boldsymbol{\mathcal{F}}_{\mathrm{ext},2}$) of the same arm. 
In this case, the net external torque is:
\begin{equation}
\boldsymbol{\tau}_\mathrm{ext}=\boldsymbol{J}_{i_1}(C_1)^\mathrm{T}\boldsymbol{\mathcal{F}}_{\mathrm{ext},1} + \boldsymbol{J}_{i_2}(C_2)^\mathrm{T}\boldsymbol{\mathcal{F}}_{\mathrm{ext},2}\;.
\label{eqn:tau_ext_multi_contact}
\end{equation}
Because the hand contact generates torque contributions across all joints between the hand and the base, the shoulder contact cannot be isolated merely by observing which joints exhibit non-zero torques. 
Only the outermost contact (at the hand) can be detected in this manner.

Furthermore, Equation~\ref{eqn:F_i} from the single-contact case is no longer applicable as

\begin{equation}
\begin{split}
\boldsymbol{\mathcal{F}}_{i_1}&=\left(\boldsymbol{J}_{i_1}^\mathrm{T}\right)^\# \boldsymbol{J}_{i_1}(C_1)^\mathrm{T}\boldsymbol{\mathcal{F}}_{\mathrm{ext},1}\\&\neq \left(\boldsymbol{J}_{i_1}^\mathrm{T}\right)^\#\boldsymbol{\tau}_\mathrm{ext}\stackrel{(\ref{eqn:tau_ext_multi_contact})}{=}\boldsymbol{\mathcal{F}}_{i_1} + \left(\boldsymbol{J}_{i_1}^\mathrm{T}\right)^\#\boldsymbol{J}_{i_2}(C_2)^\mathrm{T}\boldsymbol{\mathcal{F}}_{\mathrm{ext},2}\;.
\end{split}
\label{eqn:failed_wrench_reconstruction}
\end{equation}
As shown, applying $\left(\boldsymbol{J}_{i_1}^\mathrm{T}\right)^\#$ directly results in interference from multiple contacts.

To resolve the example from Fig.~\ref{fig:contact_situation}, we isolate only the portion of the Jacobian $\boldsymbol{J}_{i_1}$ that corresponds to the joints \emph{between} the two contact points. 
Consider the 7-DOF arm with $i_1$ being the last and $i_2$ the first link of the chain, we retain only the last six columns of $\boldsymbol{J}_{i_1}$, denoted $^6\boldsymbol{J}_{i_1}$. 
The two Jacobians then take the form
\begin{equation}
\begin{split}
\boldsymbol{J}_{i_1}^T&=\begin{pmatrix}
\boldsymbol{A}^\mathrm{T} & \boldsymbol{B}^\mathrm{T} & \boldsymbol{0}
\end{pmatrix}\\
^6\boldsymbol{J}_{i_1}^T&=\begin{pmatrix}
\boldsymbol{0} & \boldsymbol{B}^\mathrm{T} & \boldsymbol{0}
\end{pmatrix}\\
\boldsymbol{J}_{i_2}^T&=\begin{pmatrix}
\boldsymbol{C}^\mathrm{T} & \boldsymbol{0} & \boldsymbol{0}
\end{pmatrix}\;,
\end{split}
\end{equation}
where $\boldsymbol{A}$ contains the Jacobian rows for joints preceding $i_1-5$, $\boldsymbol{B}$ for joints from $i_1-5$ to $i_1$, and $\boldsymbol{C}$ for joints preceding $i_2$. 
Since the shoulder contact does not affect the joint subset represented by $\boldsymbol{B}$, it holds that
\begin{equation}
\boldsymbol{\mathcal{F}}_{i_1} = \left(^6\boldsymbol{J}_{i_1}^\mathrm{T}\right)^\# \boldsymbol{\tau}_\mathrm{ext}\;,
\label{eqn:id_J6plus}
\end{equation}
provided that $^6\boldsymbol{J}_{i_1}$ is full rank.

In unknown contact scenarios, to minimize inter-contact interference, we consistently use only the final six columns of the link Jacobian.
After estimating $\boldsymbol{\mathcal{F}}_{i_1}$, we subtract its contribution from the total torque,
\begin{equation}
\begin{split}
\boldsymbol{\tau}_\mathrm{ext}^* &= \boldsymbol{\tau}_\mathrm{ext} - \boldsymbol{J}_{i_1}^\mathrm{T}\boldsymbol{\mathcal{F}}_{i_1} \\&= \boldsymbol{\tau}_\mathrm{ext} - \boldsymbol{J}_{i_1}(C_1)^\mathrm{T}\boldsymbol{\mathcal{F}}_{\mathrm{ext},1} = \boldsymbol{J}_{i_2}(C_2)^\mathrm{T}\boldsymbol{\mathcal{F}}_{\mathrm{ext},2}\;,
\end{split}
\end{equation}
and recursively repeat this process until $\boldsymbol{\tau}_\mathrm{ext}^*$ is null. 
Contacts are thus identified sequentially from distal to proximal locations along the kinematic chain.

It is important to note that this naive procedure can fail in cases of \emph{information overlap}. 
For example, simultaneous contacts on the third link of each arm can both induce torques on the torso, invalidating Eq.~\ref{eqn:id_J6plus}, requiring the estimation of multiple contacts simultaneously. 
Our algorithm in the next section addresses such cases.
Based on the results presented in the solvability analysis, it boils down to clever counting of sensors in order to get the minimum combination of Jacobians needed for identification and isolation.

Another limitation is that this method deliberately discards redundant torque information to reduce interference. 
To address this, we separate the problem into two stages. 
First, we perform contact detection using minimal Jacobians to locate the active contact links.
Second, we perform full contact wrench and location reconstruction using Eqs.~(\ref{eqn:line_of_force_action}), (\ref{eqn:torsional_moment_projection}), and (\ref{eqn:full_ident_iso}) with the complete torque information.

\paragraph*{Algorithm:}
{\renewcommand{\baselinestretch}{1.0}
\begin{algorithm}
	\TitleOfAlgo{PPDPR}
    i := n\\
	\While{$i\ge 0$}{
        \ForEach{solvable contact situation $\boldsymbol{\mathcal{C}}$ that contains link $i+1$}{
            \For{$j=i$ \KwTo 0}{
                add information for joint $j$ to the information matrices of all contacts in $\boldsymbol{\mathcal{C}}$\\
                \If{any subset $\boldsymbol{\mathcal{D}}\subset \boldsymbol{\mathcal{C}}$ has a combined information matrix with full rank}{
                    identify the contact wrenches for all contacts in $\boldsymbol{\mathcal{D}}$\\
                    remove contacts that are below the threshold from $\boldsymbol{\mathcal{D}}$\\
                    determine force lines of action for all remining contacts in $\boldsymbol{\mathcal{D}}$\\ intersect them with respective link geometry\\
                    \If{All lines intersect}{
                        mark all links in $\boldsymbol{\mathcal{D}}$ as contact links\\
                        subtract external torque generated by identified contacts from $\boldsymbol{\tau}_\mathrm{ext}$\\
                        $i:=j-1$\\
                    }
                    goto line 4
                }
            }
        }
        \If{$\boldsymbol{\tau}_\mathrm{ext}(i) > \boldsymbol{\tau}_\mathrm{th}(i)$}{
            fall back to rm-Code
        }
        $i:=i-1$
    }
    simultaneously identify all contact wrenches for marked contact links\\
    intersect lines of force action with contact link geometry\\
	\caption{Proprioceptive multi-contact detection and estimation via physically plausible distal-to-proximal recursion. A more detailed version can be found in (Supplementary Text).}
	\label{alg:simplified}
\end{algorithm}}

Algorithm~\ref{alg:simplified} presents the pseudocode for PPDPR. 
The algorithm iterates over all contact links (lines 2, 3, 25) and all corresponding contact situations involving the current contact link (line 4).
It is important to note that the contact situations are ordered such that contacts are processed in descending order of their link indices. 
Specifically, situations with the highest first contact link (breaking ties using the second, third, etc.) are prioritized.
This ordering ensures that no contacts are missed during detection.

For each contact situation, the algorithm incrementally builds the information matrix (line 6) until a subset of contacts in the current situation becomes identifiable (line 7).
Next, for each identified contact wrench that exceeds the defined threshold (lines 8–10), the corresponding force line of action is computed and intersected with the associated link geometry (line 11).
If all force lines intersect their respective assumed contact links (line 12), the contacts are accepted. 
The generalized external joint forces generated by the identified contacts are then subtracted from $\boldsymbol{\tau}_\mathrm{ext}$ (lines 13–15). 
Afterwards, the algorithm proceeds to the next contact situation (line 17).

If no contact can be verified but the external torque on the current link exceeds the threshold, the algorithm falls back to the standard rm-Code approach (line 23).
Finally, for all accepted contacts, the full-data identification and isolation procedure is performed (lines 26–27).

\subsubsection*{Safety concept}
This section embeds the algorithm into the framework of functional safety according to IEC 61508 \cite{IEC61508}.
According to IEC 61508, safety is defined as the absence of unacceptable risks of physical injury or damage to human health, either directly or indirectly, as a result of damage to goods or the environment.
Functional safety is that part of overall safety that depends on the ability of a system or piece of equipment to provide correct responses to its input state.
As discussed before, the output of PPDPR itself is not a sufficiently reliable estimation of contact forces and therefore may not be used as a safety signal directly.
This necessitates additional safety measures.

The concept presented here, which can be applied to other algorithms of the same class as well, is based on the use of safety-certified contact switches located at the wrist of the robot and at the base, or, in the case of a humanoid, at the shoulder.
If both switches are pressed, the robot enters the \emph{whole-body teaching} mode, becoming fully passive, following the forces applied by the user.

In autonomous operation, for \emph{whole-body collision estimation during manipulation}, we assume that the robot implements a safety concept compliant with current standards, as is increasingly the case for contemporary collaborative, soft, and tactile robots.
The robot is required to offer safety functions such as safe velocities, safe range, and safe collision detection based on thresholds applied to the generalized external forces.
These are chosen such that collision forces remain within the limits defined by existing safety standards, e.g., ISO/TS 15066 \cite{iso15066}.
Moreover, we assume that a description model of the intended process forces is available in a safety-certified manner, allowing them to be distinguished from unintended forces.
The safety observer subtracts the modeled process forces from the estimated generalized external forces, and the residual signal is employed for collision detection.
This ensures that the system -- if algorithms are also implemented according to current safety regulations -- remains compliant with current robot safety standards even in the presence of functionally safe monitored manipulation forces.
As long as the system operates below the force thresholds enforced by the safety system, the output of PPDPR can be safely utilized for a wide range of purposes, including task monitoring and even active contact handling and control.
This enables, protected through a safety envelope, all tactile capabilities
outlined in Fig.~\ref{fig:technology_roadmap}, namely \emph{whole-body free-motion and manipulation teaching} as well as\emph{whole-body
contact monitoring}, even during manipulation.

\clearpage

\bibliography{citations}
\bibliographystyle{sciencemag}

\section*{Acknowledgments}
The authors would like to thank Simon Wilhelm for his Support in setting up the experiment and 3D-printing.
The software used to generate the data presented in this work and the data itself is accessible at doi:10.14459/2026mp1857675.
\paragraph*{Funding:}
This work was supported by the European Union’s Horizon 2020 research and innovation programme as part of the project I.AM. under Grant agreement ID: 871899, the Lighthouse Initiative Geriatronics by StMWi Bayern (Project X, grant no. 5140951) and the Lighthouse Initiative Geriatronics by LongLeif GaPa gGmbH (Project Y).
The authors also acknowledge the support from  the Lighthouse Initiative KI.FABRIK funded by StMWi, (Phase 1: Infrastructure as well as the research and development program under grant no. DIK0249).
\paragraph*{Author contributions:\\}
Conzeptualization: J.V., S.H.\\
Data curation: J.V., M.T.\\
Formal analysis: J.V.\\
Funding acquisition: S.H.\\
Investigation: J.V., M.T., S.H.\\
Methodology: J.V., M.T., S.H.\\
Project administration: S.H.\\
Resources: S.H.\\
Software: J.V., M.T.\\
Supervision: S.H.\\
Validation: J.V., M.T.\\
Visualization: J.V.\\
Writing – original draft: J.V., S.H.\\
Writing – review \& editing: J.V., S.H.
\paragraph*{Competing interests:}
S.H. was a shareholder of Franka Emika GmbH, the manufacturer of the used robot manipulator. 
All other authors declare no competing interests.
\paragraph*{Data and materials availability:}
The data set recorded during the experiments (raw and processed data) as well as the processing software, can be found at \cite{data}.

\subsection*{Supplementary materials}
Supplementary Text\\
References \textit{(28-\arabic{enumiv})}\\ 
Data S1

\section*{AI-Assisted Editing and Visualization}
OpenAI ChatGPT was used during manuscript preparation as an editorial. Its use was limited to English-language refinement, formulation, stylistic editing, restructuring, and streamlining of author-developed text, as well as assistance in the iterative graphical realization of selected author-created schematic figures. All scientific concepts, technical content, figure concepts and information content, data, analyses, interpretations, and conclusions were developed by the authors. AI-assisted graphical outputs were based on author-defined scientific content and were subsequently reviewed and revised by the authors. No AI-based tool was used to generate scientific results or determine the scientific conclusions of this work. The authors take full responsibility for the final manuscript.


\newpage


\renewcommand{\thefigure}{S\arabic{figure}}
\renewcommand{\thetable}{S\arabic{table}}
\renewcommand{\theequation}{S\arabic{equation}}
\renewcommand{\thepage}{S\arabic{page}}
\setcounter{figure}{0}
\setcounter{table}{0}
\setcounter{equation}{0}
\setcounter{page}{1} 

\begin{center}
\section*{Supplementary Materials for\\ \scititle}

Jonathan~Vorndamme$^{1}$,
Mario~Tröbinger$^{1}$,
and Sami~Haddadin$^{2\ast}$\\
\small$^{1}$Technische Universität München (TUM), TUM School of Computation, Information and Technology (CIT), \small{Department of Computer Engineering, Munich Institute of Robotics and Machine Intelligence (MIRMI),}\and\small{Munich 80992, Germany.}\\
\small$^{2}$Mohamed Bin Zayed University of Artificial Intelligence, Abu Dhabi, United Arab Emirates.\\
\small$^\ast$Corresponding author. Email: Sami.Haddadin@mbzuai.ac.ae
\end{center}

\subsubsection*{This PDF file includes:}
Supplementary Text\\
Captions for Data S1

\subsubsection*{Other Supplementary Materials for this manuscript:}
Data S1

\newpage

\subsection*{Preliminaries}

\subsubsection*{Floating Base Robot Model}
We consider a tree-structured floating-base robot, which may incorporate either rigid or flexible joints, with joint position vector denoted by $\boldsymbol{q}_\mathrm{J}$. 
The pose of the floating base is represented by its position $\boldsymbol{r}_\mathrm{B}$ and orientation $\boldsymbol{\varphi}_\mathrm{B}$. 
In this work, we adopt a position vector and Euler angles to describe base pose; however, other representations -- such as (dual) quaternions \cite{Goldman2023}, Cardan angles, rotation matrices, or axis-angle formulations \cite{Craig2005} -- can equivalently be used, requiring only the appropriate adaptation of matrices and vectors in Eqs. (\ref{eqn:model_extended}–\ref{eqn:omega_phiD}).

The floating base is modeled as a virtual unactuated 6-DOF joint connecting the robot to the inertial world frame. 
The robot dynamics, expressed in terms of the classical base quasi-velocity $\boldsymbol{v}_\mathrm{B} = \begin{pmatrix} \dot{\boldsymbol{r}}_\mathrm{B} & \boldsymbol{\omega}_\mathrm{B} \end{pmatrix}^\mathrm{T}$, can be written (see \cite{HaddadinDeAlb2017} for the derivation in flexible-joint settings) as:
\begin{gather}
\begin{pmatrix}
\boldsymbol{M}_\mathrm{BB}(\boldsymbol{q}) & \boldsymbol{M}_\mathrm{BJ}(\boldsymbol{q}) \\
\boldsymbol{M}_\mathrm{JB}(\boldsymbol{q}) & \boldsymbol{M}_\mathrm{JJ}(\boldsymbol{q}_\mathrm{J}) \\
\end{pmatrix}
\begin{pmatrix}
\dot{\boldsymbol{v}}_\mathrm{B} \\
\ddot{\boldsymbol{q}}_\mathrm{J}
\end{pmatrix}
+
\begin{pmatrix}
\boldsymbol{C}_\mathrm{B}(\boldsymbol{q},\boldsymbol{v}) \\
\boldsymbol{C}_\mathrm{J}(\boldsymbol{q},\boldsymbol{v})
\end{pmatrix}
\begin{pmatrix}
\boldsymbol{v}_\mathrm{B} \\
\dot{\boldsymbol{q}}_\mathrm{J}
\end{pmatrix}
+
\begin{pmatrix}
\boldsymbol{g}_\mathrm{B}(\boldsymbol{q}) \\
\boldsymbol{g}_\mathrm{J}(\boldsymbol{q}) \\
\end{pmatrix}
=
\begin{pmatrix}
\boldsymbol{0} \\
\boldsymbol{\tau}_\mathrm{Jm} \\
\end{pmatrix}
-
\begin{pmatrix}
\boldsymbol{0} \\
\boldsymbol{\tau}_\mathrm{Jf} \\
\end{pmatrix}
+
\begin{pmatrix}
\boldsymbol{\tau}_\mathrm{B,ext} \\
\boldsymbol{\tau}_\mathrm{J,ext} \\
\end{pmatrix}.
\label{eqn:model_extended}
\end{gather}
Here, subscript “B” refers to base-related quantities, and “J” to joint-related ones \cite{NenchevKonTsu2019}. 
Although various velocity representations are valid, the one adopted here ensures that $\boldsymbol{\tau}_\mathrm{B,ext} = \boldsymbol{\mathcal{F}}_\mathrm{ext}$ when an external wrench $\boldsymbol{\mathcal{F}}_\mathrm{ext}$ acts on the base.

The dynamic terms are defined as follows.
The base inertia is denoted by $\boldsymbol{M}_\mathrm{BB}$, the inertial effects of joint acceleration on the base by $\boldsymbol{M}_\mathrm{BJ}$, the inertial effects of base acceleration on the joints by $\boldsymbol{M}_\mathrm{JB}$, the joint inertia matrix by $\boldsymbol{M}_\mathrm{JJ}$, the centrifugal and Coriolis terms of the base by $\boldsymbol{C}_\mathrm{B}$, the Centrifugal and Coriolis terms of the joints by $\boldsymbol{C}_\mathrm{J}$, the generalized gravitational forces at the base by $\boldsymbol{g}_\mathrm{B}$, the generalized gravitational forces at the joints by $\boldsymbol{g}_\mathrm{J}$, the generalized external forces acting on the base by $\boldsymbol{\tau}_\mathrm{B,ext}$, the generalized external forces at the joints by $\boldsymbol{\tau}_\mathrm{J,ext}$, the generalized motor forces at the joints by $\boldsymbol{\tau}_\mathrm{Jm}$ and the generalized friction forces in the joints by $\boldsymbol{\tau}_\mathrm{Jf}$.

The combined state and velocity vectors are defined as:
\begin{equation}
\boldsymbol{q} =\begin{pmatrix} \boldsymbol{r}_\mathrm{B}^\mathrm{T} & \boldsymbol{\varphi}_\mathrm{B}^\mathrm{T} & \boldsymbol{q}_\mathrm{J}^\mathrm{T}\end{pmatrix}^\mathrm{T},\quad \boldsymbol{v} = \begin{pmatrix} \dot{\boldsymbol{r}}_\mathrm{B}^\mathrm{T} & \boldsymbol{\omega}_\mathrm{B}^\mathrm{T} & \dot{\boldsymbol{q}}_\mathrm{J}^\mathrm{T}\end{pmatrix}^\mathrm{T}.
\end{equation}

This formulation can be compactly expressed as:
\begin{equation}
\boldsymbol{M}(\boldsymbol{q})\dot{\boldsymbol{v}}+\boldsymbol{C}(\boldsymbol{q},\boldsymbol{v})\boldsymbol{v}+\boldsymbol{g}(\boldsymbol{q})=\boldsymbol{\tau}_\mathrm{m}-\boldsymbol{\tau}_\mathrm{f}+\boldsymbol{\tau}_\mathrm{ext}\;,
\label{eqn:indyn_lumped}
\end{equation}
where $\boldsymbol{M}$, $\boldsymbol{C}$, $\boldsymbol{g}$, $\boldsymbol{\tau}_\mathrm{m}$, $\boldsymbol{\tau}_\mathrm{f}$, and $\boldsymbol{\tau}_\mathrm{ext}$ represent the lumped inertia matrix, centrifugal and Coriolis matrix, generalized gravitational forces, generalized motor forces, generalized friction forces, and generalized external forces, respectively.

The robot is assumed to be equipped with an arbitrary number of 6-DOF F/T sensors distributed throughout the kinematic structure. 
All non-joint-space entities (e.g., wrenches, twists, Jacobians) are expressed in the world-fixed frame $W$, and coordinate frame indices are omitted for brevity. 
A robot mounted on a 6-DOF F/T sensor is modeled equivalently to a floating-base system (with base position and velocity constrained to a constant value).

\subsubsection*{Contact Jacobian}
The relationship between an external wrench $\boldsymbol{\mathcal{F}}_\mathrm{ext}=\begin{pmatrix}\boldsymbol{f}_\mathrm{ext}^\mathrm{T} & \boldsymbol{m}_\mathrm{ext}^\mathrm{T}\end{pmatrix}^\mathrm{T}$ and the resulting generalized external joint forces $\boldsymbol{\tau}_\mathrm{ext}$ can be expressed using the geometric contact Jacobian $\boldsymbol{J}_i(C)$ at a contact point $C$ on link $i$ as:
\begin{equation}
\boldsymbol{\tau}_{\mathrm{ext}}=
\begin{pmatrix} \boldsymbol{\tau}_{\mathrm{B,ext}}
\\
\boldsymbol{\tau}_{\mathrm{J,ext}}
\end{pmatrix}
=
\boldsymbol{J}_i(C)^\mathrm{T}
\boldsymbol{\mathcal{F}}_{\mathrm{ext}} =
\begin{pmatrix}
\boldsymbol{I}_3 & - \boldsymbol{S}(\boldsymbol{r}_{BC}) \boldsymbol{J}_\omega & \boldsymbol{J}_{i,\mathrm{Jt}}(C)\\
\boldsymbol{0} & \boldsymbol{J}_\omega &  \boldsymbol{J}_{i,\mathrm{Jr}}(C)
\end{pmatrix}
^\mathrm{T}
\begin{pmatrix} \boldsymbol{f}_{\mathrm{ext}}
\\
\boldsymbol{m}_{\mathrm{ext}} \nonumber
\end{pmatrix},
\end{equation}
where $\boldsymbol{I}_3$ denotes the $3\times 3$ identity matrix, $\boldsymbol{f}_\mathrm{ext}$ and $\boldsymbol{m}_\mathrm{ext}$ represent the external force and moment, respectively. 
The matrices $\boldsymbol{J}_{i,\mathrm{Jt}}(C)$ and $\boldsymbol{J}_{i,\mathrm{Jr}}(C)$ are implicitly defined following the formulations in \cite{OttHenLee2013,BouyarmaneKhe2012}:
\begin{equation}
\dot{\boldsymbol{r}}_C=\boldsymbol{J}_{i,\mathrm{Jt}}(C)\dot{\boldsymbol{q}}_\mathrm{J},\quad
\boldsymbol{\omega}_i=\boldsymbol{J}_{i,\mathrm{Jr}}(C)\dot{\boldsymbol{q}}_\mathrm{J}.
\end{equation}
The matrix $\boldsymbol{J}_\omega$ maps the time derivative of the base orientation $\boldsymbol{\varphi}_\mathrm{B}$ to the base angular velocity $\boldsymbol{\omega}_\mathrm{B}$:
\begin{equation}
\boldsymbol{\omega}_\mathrm{B}=\boldsymbol{J}_\omega(\boldsymbol{\varphi}_\mathrm{B})\dot{\boldsymbol{\varphi}}_\mathrm{B}
\label{eqn:omega_phiD}
\end{equation}
The vector $\boldsymbol{r}_{BC}$ denotes the position vector from the base frame $B$ to the contact point $C$, and $\boldsymbol{S}(\cdot)$ is the skew-symmetric matrix operator.

\emph{Remark:} The authors in \cite{FlaccoPaoKhe2016} note that this formulation of generalized external forces is not consistent from an internal point of view. 
However, it remains valid for the accurate computation of external wrenches, which is the primary objective of this work. 
Therefore, the classical model is used without loss of generality. 

Following the derivation in \cite{HaddadinDeAlb2017}, the contact Jacobian can be factorized as:
\begin{equation}
\boldsymbol{J}_i(C)^\mathrm{T} = \boldsymbol{J}_i^\mathrm{T}\boldsymbol{J}(i,C)^\mathrm{T} = \boldsymbol{J}_i^\mathrm{T} \begin{pmatrix}\boldsymbol{I}_3&\boldsymbol{0}\\\boldsymbol{S}(\boldsymbol{r}_{i,C})&\boldsymbol{I}_3\end{pmatrix}\;.
\end{equation}
where $\boldsymbol{r}_{i,C}\in\mathbb{R}^3$ is the vector from the origin of the link $i$ frame to the contact point $C$, and $\boldsymbol{J}_i$ is the geometric Jacobian associated with the origin of link $i$.

The external wrench $\boldsymbol{\mathcal{F}}_{S,\mathrm{ext}}$ measured by a sensor $S$ in response to an external wrench $\boldsymbol{\mathcal{F}}_\mathrm{ext}$ acting at point $C$ is given by:
\begin{equation}
\boldsymbol{\mathcal{F}}_{S,\mathrm{ext}} :=\begin{pmatrix}\boldsymbol{I}_3&\boldsymbol{0}\\\boldsymbol{S}(\boldsymbol{r}_{S,C})&\boldsymbol{I}_3\end{pmatrix}\boldsymbol{\mathcal{F}}_\mathrm{ext},
\end{equation}
if and only if the sensor $S$ is located along the kinematic path between contact point $C$ and the base. 
Otherwise, $\boldsymbol{\mathcal{F}}_{S,\mathrm{ext}} := \boldsymbol{0}$.
\subsubsection*{Link and Joint Numbering}
%
Links and joints are indexed according to the following convention.
The base link is designated as link 1, and joint $i$ is defined as the actuator connecting link $i+1$ to the remainder of the robot.
In general, if $i < j$, then joint $i$ is assumed to lie within the kinematic chain extending from the base to joint $j$, unless a joint $k$ exists with $i < k < j$ that connects an end-effector to the robot.
For example, consider a configuration in which joints 1–6 comprise the left leg and joints 7–12 the right leg; in this case, joint 1 is not part of the kinematic chain from the base to joint 7 because joint 6 establishes the connection to the left foot, which acts as an end-effector.

For an end-effector associated with link $i+1$, joint $i+1$ is assigned by identifying the link closest to $i+1$ in the chain from the base that (i) has more than one successor and (ii) has at least one successor that remains unnumbered.
This hierarchical rule ensures that all joints belonging to one limb are numbered before moving on to another limb.
For instance, the left leg may be assigned joint indices 1–6, followed by the right leg with indices 7–12, thereby avoiding interleaved indexing of hips, knees, or ankles across multiple limbs.

%
This numbering ensures a consistent and consecutive ordering of joints and links within each kinematic chain, with each link connected to no more than two joints -- typical for serial limbs such as humanoid arms and legs.
It is particularly important for PPDPR (algorithm~\ref{alg:det_iso_ide}), which assumes that links with higher indices lie further from the base, unless an end-effector interrupts the kinematic path.

\subsection*{Implementation}
\renewcommand{\baselinestretch}{0.7}
\begin{algorithm}
	\TitleOfAlgo{PPDPR}
	$\boldsymbol{\mathcal{A}}=\emptyset$, $\boldsymbol{\mathcal{C}}=\emptyset$, $\boldsymbol{\mathcal{O}}=\emptyset$, $\boldsymbol{\mathcal{R}}=\emptyset$, $i$ = $n$, $\boldsymbol{\tau}_\mathrm{ext}=\hat{\boldsymbol{\tau}}_{\mathrm{ext}}$\\
	\While{$i\ge0$}{
		\ForEach{$C\in\boldsymbol{\mathcal{O}}$}{
			\If{$P(A(C))=i+1$}{
				$A(C):=i+1$,
				$C\to\boldsymbol{\mathcal{A}}$ 
			}
		}
		\eIf{$\boldsymbol{\mathcal{A}}=\emptyset$}{
			\If{$i \notin \boldsymbol{\mathcal{C}} \land\operatorname{any}(\boldsymbol{\tau}_\mathrm{ext}^*(i)>\boldsymbol{\tau}_{\mathrm{ext,th}}^*(i))$}{
				$C$ = new, 
				$L(C):=i+1$,
                $A(C):=i+1$,
				$\boldsymbol{I}(C):=\boldsymbol{I}^*(i)$,
				$C\to\boldsymbol{\mathcal{O}}$,
				$C\to\boldsymbol{\mathcal{A}}$
			}
		}	{
			\ForEach{$C\in\boldsymbol{\mathcal{A}}$}{
				$\boldsymbol{I}(C):=\boldsymbol{I}(C)+\boldsymbol{I}^*(i)$
			}
		}
		\If{$(\boldsymbol{\mathcal{A}}\neq\emptyset \land \operatorname{rank}\left(\boldsymbol{I}(\boldsymbol{\mathcal{A}}(1)){}\dots{}\boldsymbol{I}(\boldsymbol{\mathcal{A}}(n_\mathcal{A}))\right)=6n_\mathcal{A}) \lor i=0$}{
			$\boldsymbol{\mathcal{F}}_\mathrm{ext}(\boldsymbol{\mathcal{A}}):=\left(\boldsymbol{I}(\boldsymbol{\mathcal{A}}(1)){}\dots{}\boldsymbol{I}(\boldsymbol{\mathcal{A}}(n_\mathcal{A}))\right)^\#\boldsymbol{\tau}_\mathrm{ext}$\\\vspace*{0.5mm}
            $\boldsymbol{\mathcal{A}}^*:=\{C\in\boldsymbol{\mathcal{A}}:\boldsymbol{\mathcal{F}}_\mathrm{ext}(\boldsymbol{C}) > \boldsymbol{\mathcal{F}}_\mathrm{ext,th}\}$\\
            \eIf{$\left(\boldsymbol{S}^\mathrm{T}(\boldsymbol{f}_\mathrm{ext}(C))\right)^\#\boldsymbol{m}_\mathrm{ext}(C)+\lambda\boldsymbol{f}_\mathrm{ext}(C) \cap \boldsymbol{\mathcal{S}}_{L(C)} \neq \emptyset~\forall~ C\in\boldsymbol{\mathcal{A}}^*$}{
                \ForEach{$C\in \boldsymbol{\mathcal{A}}^*$}{
                    $C\to\boldsymbol{\mathcal{R}}$,
                    $J(i,C) \to \boldsymbol{\mathcal{C}}$,
                    $\boldsymbol{\mathcal{O}}\to C$,
                    $\boldsymbol{\tau}_\mathrm{ext}:=\boldsymbol{\tau}_\mathrm{ext}-\boldsymbol{I}(C)\boldsymbol{\mathcal{F}}_{\mathrm{ext}}(C)$,
                }
            }{   
                \Do{$J(C^*) \in \cup_{C\in\boldsymbol{\mathcal{A}}} J(i,C)$}{
                    $C^*:=\boldsymbol{\mathcal{A}}^*(n_{\boldsymbol{\mathcal{A}}^*})$,
                    $\boldsymbol{\mathcal{O}} \to \boldsymbol{\mathcal{A}}^*(n_{\boldsymbol{\mathcal{A}}^*})$,
                    $\boldsymbol{\mathcal{A}}^* \to \boldsymbol{\mathcal{A}}^*(n_{\boldsymbol{\mathcal{A}}^*})$\\
                    \ForEach{$D \in \boldsymbol{\mathcal{A}}^*$}{
                        \ForEach{$j\in J(i,D) \cap J(i,C^*)$}{
                            $\boldsymbol{I}(D):=\boldsymbol{I}(D)-\boldsymbol{I}^*(j)$
                        }
                        $A(D):=\min_{j\in J(i,D) \backslash J(i,C^*)}j$
                    }
                    \While{$J(C^*)\in\boldsymbol{\mathcal{C}}$}{
                        $L(C^*):=L(C^*)-1$
                    }
                }
                \If{$n_{\boldsymbol{\mathcal{A}}^*} = 1 \land \boldsymbol{\tau}_\mathrm{ext}(J(P(C^*))) >\boldsymbol{\tau}_\mathrm{ext,th}(J(P(C^*)))$}{
                    fall back to rm-Code
                }
                $i:=J(C^*)$,
                $A(C^*):=L(C^*)$,
                $\boldsymbol{I}(C^*):=\boldsymbol{I}^*(i)$,
                $C^* \to \boldsymbol{\mathcal{O}}$
            }
        }
		$i:=i-1$, $\boldsymbol{\mathcal{A}}=\emptyset$\\
	}
	$\boldsymbol{\mathcal{F}}_{\mathrm{ext}}(\boldsymbol{\mathcal{R}}):=\left(\boldsymbol{I}(\boldsymbol{\mathcal{R}}(1)){}\dots{}\boldsymbol{I}(\boldsymbol{\mathcal{R}}(n_\mathcal{R}))\right)^\#\hat{\boldsymbol{\tau}}_{\mathrm{ext}}$\\
	\ForEach{$C\in\boldsymbol{\mathcal{R}}$}{
		$\boldsymbol{r}_C = \left(\boldsymbol{S}^\mathrm{T}(\boldsymbol{f}_\mathrm{ext}(C))\right)^\#\boldsymbol{m}_\mathrm{ext}(C)+\lambda\boldsymbol{f}_\mathrm{ext}(C) \cap L(C)$
	}
	\caption{Multi-contact detection, isolation and identification for robots with F/T sensors}
	\label{alg:det_iso_ide}
\end{algorithm}
Intuitively, the PPDPR algorithm (Algorithm~\ref{alg:det_iso_ide}) addresses the problem of multi-contact detection and estimation through a structured three-step process. 
First, it recursively hypothesizes possible contact locations and constructs the corresponding information matrices.
Joint information is added iteratively to the information matrix until the accumulated information is sufficient to enable a reliable pre-estimation of contact wrenches.
Second, the algorithm validates these pre-estimated contacts by checking whether the estimated force lines of action intersect the geometries of the initially assumed contact links.
Finally, all validated contacts are consolidated into a unified estimate of the contact wrenches using the formulation provided in Equation~\eqref{eqn:final_estimation}.
%

In essence, contact detection begins at the robot extremities and progressively accumulates contact information until a reliable pre-estimation is achieved.
If the contact was validated by an intersection between the force line of action and the robot geometry, its contribution is subtracted from the measurement signals, allowing for the identification of contacts closer to the base. 
This process continues until all sensor data have been processed and, ideally, all external contacts have been identified.

The final estimation of contact wrenches is performed using
\begin{equation}
\setlength\arraycolsep{2pt}
\begin{pmatrix}\boldsymbol{\mathcal{F}}_{\mathrm{ext},B,1}^\mathrm{T} & \dots & \boldsymbol{\mathcal{F}}_{\mathrm{ext},B,n_C}^\mathrm{T}\end{pmatrix} =\begin{pmatrix} \boldsymbol{I}(l_{C_1}) & \dots & \boldsymbol{I}(l_{C_{n_C}})\end{pmatrix}^\#\hat{\boldsymbol{\tau}}_{\mathrm{ext}}\;,
\label{eqn:final_estimation}
\end{equation}
followed by a final contact isolation step. 
Here, $l_{C_i}$ denotes the link at which contact $C_i$ occurs, and $n_C$ is the total number of detected contacts.

Because the number and distribution of contacts affecting any given sensor is not known a priori, PPDPR aims to use the minimum number of sensors necessary to pre-identify each contact. 
This minimizes the risk of incorporating conflicting data. 
The validity of the information matrix is verified via a rank check (Line 18 in the pseudo-code). Although more sophisticated checks (e.g., evaluating the condition number) could be employed, a simpler rank-based approach is used for clarity.

Special attention is required when sensors span multiple kinematic chains (e.g., a back-mounted sensor covering both arms). 
In such cases, multiple contacts -- such as those at the left and right elbows -- may need to be identified simultaneously. 
PPDPR handles such scenarios by detecting them early (Line 5) and constructing a combined information matrix (Line 19) to resolve them.

\noindent\textbf{Notation.} The pseudo-code employs a set-based notation to manage contact processing throughout the algorithm.
The set $\boldsymbol{\mathcal{A}}$ denotes the active contacts that influence joint $i$, while $\boldsymbol{\mathcal{C}}$ contains the closed joints -- those that have already been fully processed.
The set $\boldsymbol{\mathcal{O}}$ represents contact candidates that have not yet undergone pre-estimation.
Finally, $\boldsymbol{\mathcal{R}}$ is the resulting collection of contacts that have been verified through intersection validation.

%
Elements of a set can be accessed using standard indexing, e.g., $\boldsymbol{\mathcal{A}}(1)$ denotes the first element in $\boldsymbol{\mathcal{A}}$.
The operator $x\to\boldsymbol{\mathcal{A}}/\boldsymbol{\mathcal{C}}/\boldsymbol{\mathcal{O}}/\boldsymbol{\mathcal{R}}$ denotes adding $x$ to the respective set, while $\boldsymbol{\mathcal{A}}/\boldsymbol{\mathcal{C}}/\boldsymbol{\mathcal{O}}/\boldsymbol{\mathcal{R}}\to x$ denotes removal.
The contact wrench is denoted by $\boldsymbol{\mathcal{F}}_\mathrm{ext}(C) = \begin{pmatrix}\boldsymbol{f}_\mathrm{ext}(C)^\mathrm{T} & \boldsymbol{m}_\mathrm{ext}(C)^\mathrm{T} \end{pmatrix}^\mathrm{T}$, where $\boldsymbol{f}_\mathrm{ext}(C)$ and $\boldsymbol{m}_\mathrm{ext}(C)$ are the contact force and moment, respectively. 
The vector $\boldsymbol{r}_C$ denotes the contact location.
The link associated with a contact $C$ or location $\boldsymbol{r}_C$ is denoted by $L(\cdot)$, with its predecessor link represented by $P(\cdot)$. 
The \emph{active link} $A(C)$ refers to the most proximal joint already processed that is affected by contact $C$, while $L(\boldsymbol{r}_C)$ denotes the link surface on which the contact point $\boldsymbol{r}_C$ lies. 
The size of any set is denoted by $n$ with the corresponding set symbol as subscript.

The vector $\boldsymbol{\tau}_\mathrm{ext}^*(i)$ is initialized with the entries of $\boldsymbol{\tau}_\mathrm{ext}$ corresponding to joint $i$. 
Then, the entries corresponding to the predecessors of joint $i$ are successively added until the total number of accumulated rows is greater than or equal to 6.
This threshold is based on the number of independent equations needed for a spatial wrench (3 forces + 3 moments). 
Specifically, a revolute or prismatic joint contributes one row (corresponding to its single degree of freedom (DOF)), while a F/T sensor or a free-floating base joint contributes six rows (corresponding to the full spatial wrench it measures).

To isolate contributions of individual joints, we define the information matrix of joint $i$ as
\begin{equation}
\boldsymbol{I}^*(i) := \boldsymbol{I}(i) - \boldsymbol{I}(P(i))\;,
\end{equation}
where $P(i)$ denotes the predecessor of link $i$.
Note that joint $i$ connects link $i+1$ to the rest of the robot, and the rows of the information matrix are identical for links with non-zero influence from the same set of joints.

\noindent\textbf{Pseudo-code Breakdown.} The PPDPR pseudo-code proceeds through a structured sequence of steps, which are described here in detail.
Initially, all sets -- including $\boldsymbol{\mathcal{A}}$, $\boldsymbol{\mathcal{C}}$, $\boldsymbol{\mathcal{O}}$, and $\boldsymbol{\mathcal{R}}$ -- are initialized as empty.
The joint index $i$ is set to the most distal joint, and the external joint torque vector $\boldsymbol{\tau}_\mathrm{ext}$ is initialized with its estimate $\hat{\boldsymbol{\tau}}_\mathrm{ext}$ (line 2).
The algorithm then enters a reverse traversal loop, iterating from distal to proximal joints (line 3, 44).

For each contact candidate $C$ in the set $\boldsymbol{\mathcal{O}}$, the algorithm checks whether $P(A(C)) = i+1$ holds (line 4-5).
If so, the active link assignment $A(C)$ is updated to $i+1$, and $C$ is added to the active contact set $\boldsymbol{\mathcal{A}}$ (line 6).
A check is then performed to determine whether $\boldsymbol{\mathcal{A}}$ is non-empty (line 9).
If it is empty, the external torque $\boldsymbol{\tau}_\mathrm{ext}^*(i)$ is evaluated against a predefined threshold $\boldsymbol{\tau}_\mathrm{ext,th}^*(i)$ (line 10).
If the threshold is exceeded, a new contact is hypothesized, and its initial properties -- i.e. the active link, information matrix, and contact link -- are initialized accordingly (line 11).

In cases where $\boldsymbol{\mathcal{A}}$ is non-empty, the algorithm updates the corresponding rows of the information matrices for all active contacts (line 14-16).
When sufficient information has been gathered, indicated by the matrices reaching full rank or when reaching the base joint, the algorithm proceeds to pre-estimate the contact wrenches using the Moore-Penrose pseudoinverse (line 18-19).
These pre-estimated wrenches are then evaluated against a minimum force threshold (e.g., 5~N) (line 20).
If the estimated forces exceed this threshold, validation is performed by verifying whether the force lines of action intersect the respective contact link geometries (line 21).

Once validated, the corresponding contacts are transferred to the result set $\boldsymbol{\mathcal{R}}$, the associated joints are marked as processed, and the identified contact wrenches are subtracted from $\boldsymbol{\tau}_\mathrm{ext}$ (line 22-24).
If validation fails, the most recently added contact is removed from both $\boldsymbol{\mathcal{A}}$ and $\boldsymbol{\mathcal{O}}$, and temporarily stored in $C^*$ (line 27).
The information matrices and active links of the remaining contacts are rolled back to the state after processing the last joint that wasn't affected by $C^*$ (line 28-33).
The algorithm then steps back along the kinematic chain to update $L(C^*)$ until an unprocessed joint is identified (line 34-36).
If $J(C^*)$ is affected by any contact in $\boldsymbol{\mathcal{A}}$ -- i.e. information lap would render contact identification impossible -- the procedure is repeated and another contact is removed (line 37).

In scenarios where only one contact remains after this procedure and its corresponding joint exceeds the detection threshold, the algorithm falls back to standard rm-Code (line 38-40).
Otherwise, $C^*$ is treated as a potentially valid contact, reinitialized, and reinserted into the set $\boldsymbol{\mathcal{O}}$ (line 41).
The joint index $i$ is then decremented, and $\boldsymbol{\mathcal{A}}$ is reset (line 44).
After all joints have been processed, the algorithm uses the accumulated information matrices to compute the final contact wrench estimation via Equation~\eqref{eqn:final_estimation} (line 46), and completes the process by performing final contact isolation through intersection of the estimated force lines of action with the robot’s geometry (line 47-49).

Note that force lines of action may intersect the robot's surface at multiple points. 
In this work, the intersection with the smallest $\lambda$ value (closest to the contact origin and assuming a pushing force) is selected. 
If no intersection is found -- e.g., due to noise in $\boldsymbol{\tau}_\mathrm{ext}$ -- the algorithm selects the point on the relevant link surface that is closest to the force line of action.

\end{document}